%% file: main.tex
\documentclass[10pt,twocolumn,letterpaper]{article}

\usepackage{cvpr}              

\input{preamble}

\definecolor{cvprblue}{rgb}{0.21,0.49,0.74}
\usepackage[pagebackref,breaklinks,colorlinks,allcolors=cvprblue]{hyperref}

\def\confName{CVPR}
\def\confYear{2027}

\title{SpoTTA: Precise Event Spotting Through Practical Test-Time Adaptation}

\author{
Ahmad Sait\textsuperscript{1}, 
Shyma Alhuwaider\textsuperscript{1}, 
Merey Ramazanova\textsuperscript{1}, 
Andrés Villa\textsuperscript{1}, 
Abdelrahman Eldesokey\textsuperscript{1}, \\
Anthony Cioppa\textsuperscript{2}, 
Katie Mills\textsuperscript{3,4}, 
Johsan Billingham\textsuperscript{3}, 
Kerry Peek\textsuperscript{3,5}, 
Bernard Ghanem\textsuperscript{1}, 
Silvio Giancola\textsuperscript{1}
\\[0.5em]
\parbox{0.95\textwidth}{%
    \centering
    \textsuperscript{1}King Abdullah University of Science and Technology
    \quad
    \textsuperscript{2}Université de Liège
    \quad
    \textsuperscript{3}Fédération Internationale de Football Association
    \quad
    \textsuperscript{4}Sheffield Hallam University
    \quad
    \textsuperscript{5}University of Sydney
}
}

\begin{document}
\maketitle

\begin{strip}
    \centering
    \includegraphics[width=\linewidth]{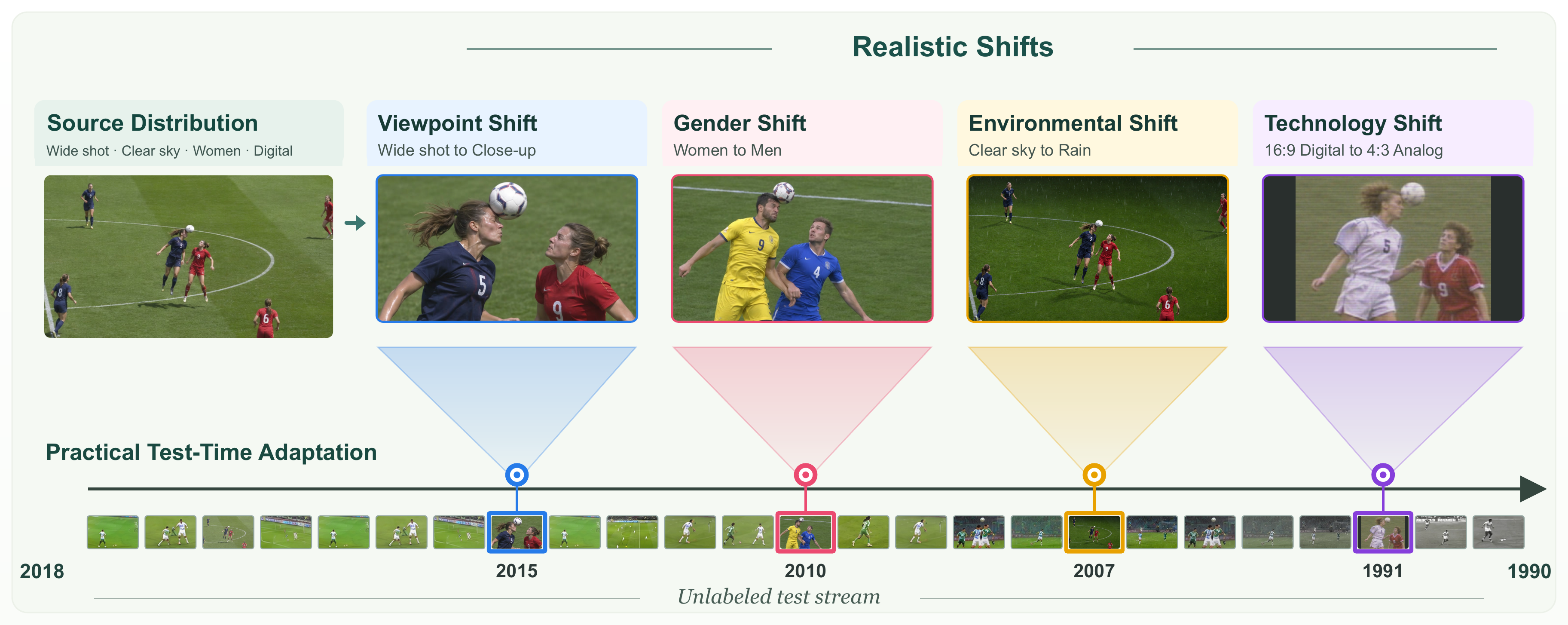}
    \captionsetup{hypcap=false}
    \captionof{figure}{
        \textbf{Only time will show you how the world changes, not another synthetic benchmark.}
        We show how 3 decades of footage provide realistic examples of natural shifts, caused by changing broadcast technology, camera viewpoints, athlete genders, environmental conditions, and more.
        SpoTTA enables unsupervised online adaptation of precise event spotting models to continually shifting distributions.
    }
    \captionsetup{hypcap=true}
    \label{fig:teaser}
\end{strip}

\input{sec/0_abstract}

\input{sec/1_intro}

\input{sec/2_related}
\input{sec/3_method}
\input{sec/4_results}
\input{sec/5_conclusion}
\section*{LLM Usage Statement}
Claude Code was used to assist with code implementation and experimentation. GPT-6 was used for manuscript corrections, including grammar, clarity, and phrasing, as well as figure generation. All LLM-assisted outputs were reviewed and validated by the authors.

The largest amount of LLM use (Claude Code) was to assist us with coding up many pseudo-coded ideas and running experiments. The results of those experiments were reviewed by us and if a failure, we return to making up ideas and the process continues. GPT-6 was assisting in writing but was a burden more than a helping hand: it was very technical in sections of the paper where readers wouldn't need to care about the technical details just yet. The figures were also generated with GPT and were edited to remove unnecessary technical information.

{
    \small
    \bibliographystyle{ieeenat_fullname}
    \bibliography{main}
}


\begin{suppreferences}{main}  
\input{sec/X_suppl}
\clearpage 
\makeatletter
\global\@colroom\textheight
\global\vsize\textheight
\makeatother
\end{suppreferences}

\end{document}

%% file: preamble.tex
\usepackage{graphicx}%
\graphicspath{{figures/}}
\usepackage{subcaption}%
\usepackage{multirow}%
\usepackage{amsmath,amssymb,amsfonts}%
\usepackage{amsthm}%
\usepackage{mathrsfs}%
\usepackage[title]{appendix}%
\usepackage{xcolor}%
\usepackage{textcomp}%
\usepackage{manyfoot}%
\usepackage{booktabs}%
\usepackage{algorithm}%
\usepackage{algorithmicx}%
\usepackage{algpseudocode}%
\usepackage{listings}%
\usepackage{fontawesome5}
\usepackage{makecell}     
\usepackage{placeins}
\usepackage{dblfloatfix}

\newcommand{\pos}[1]{\textcolor{green!60!black}{#1}}
\newcommand{\negd}[1]{\textcolor{red!80!black}{#1}}
\usepackage{fontawesome5}
\usepackage{multirow}
\usepackage{cuted}

\usepackage{graphicx}

\renewcommand{\faSun}{%
  \includegraphics[height=1.7ex]{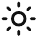}%
}
\renewcommand{\faMoon}{%
  \includegraphics[height=1.7ex]{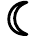}%
}
\renewcommand{\faMars}{%
  \includegraphics[height=1.7ex]{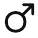}%
}
\renewcommand{\faVideo}{%
  \includegraphics[height=1.7ex]{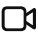}%
}
\renewcommand{\faSearch}{%
  \includegraphics[height=1.7ex]{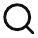}%
}
\renewcommand{\faClock}{%
  \includegraphics[height=1.7ex]{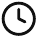}%
}

\usepackage{cvprsupprefs}

\newcommand{\mysection}[1]{\noindent\textbf{#1}}

%% file: sec/0_abstract.tex
\begin{abstract}
The task of precise event spotting consists in locating the exact frames at which events occur in a long, untrimmed video. 
Across a realistic dataset of historical football footage, visual shifts caused by new camera viewpoints, environmental conditions, athlete genders and broadcast technology can hinder spotting performance.
Moreover, when events are sparse throughout the game, self-training can reinforce biased predictions toward the dominant background class.
To address these limitations, we propose \emph{SpoTTA}, a practical test-time adaptation framework for precise event spotting that addresses continuous visual drift and extreme event sparsity.
SpoTTA introduces
(1) a confidence-gated action-clip memory bank that concentrates the self-training signal on the sparse event clips, 
(2) an adaptive source-free batch-normalization tether that pulls the running normalization statistics near their frozen source values, and
(3) a drift-adaptive teacher update scheduler. 
We evaluate SpoTTA on an historical World Cup dataset HistWC that covers three decades of naturally shifting football broadcast, with frame-level header annotations.
Our results show that SpoTTA robustly handles a long stream of era transitions and distribution shifts without collapsing, raising average tight mAP from the unadapted source model's performance of $48.03$ to $52.02$, enabling consistent automated analysis of historical football footage.
\end{abstract}

%% file: sec/1_intro.tex
\section{Introduction}
\label{sec:intro}

Precise event spotting (PES) identifies the frames at which events occur in a long, untrimmed video~\cite{Giancola_2025}. 
Recent methods have improved spotting across sports~\cite{Cioppa2020AContextaware, deliege2021soccernetv2, rao2025towards, shao2020finegym, wang2023shuttleset, hong2022spotting}, but performance can degrade when test footage differs from the training data~\cite{cabado2024beyond}.
In a continuous video stream, the visual distribution, also called \emph{domain}, can shift continually while the events of interest occupy only a small fraction of frames.
These challenges are particularly evident in historical football broadcasts, as illustrated in Figure~\ref{fig:teaser}, where the scenes depict changes in camera work, match conditions, broadcast technology, as well as differences between women's and men's tournaments, among other factors. 

Test-Time Adaptation (TTA) addresses domain shift by adapting a pre-trained model to unlabeled target data during inference, without requiring access to the original training data. 
However, many early TTA methods assume that test samples arrive as independent and identically distributed ($i.i.d.$) batches from a fixed target distribution \cite{li2016revisiting, schneider2020improving, wang2020tent}. 
Historical sports broadcasts break these assumptions, as consecutive frames are temporally correlated while visual distributions shift continually across different eras, environments, and broadcast technologies.
%
Practical Test-Time Adaptation (PTTA) addresses these conditions, with methods such as RoTTA and its follow up works developed primarily for image classification~\cite{yuan2023robust,gong2023sotta,hoang2024petta}. 
Evaluating PTTA for precise event spotting, however, requires long video streams with sparse and precisely annotated events and naturally occurring distribution shifts. 
Existing PES benchmarks primarily focus on event localization~\cite{deliege2021soccernetv2} or cross-domain transfer~\cite{cabado2024beyond}, without evaluating long-horizon adaptation across successive, naturally evolving domains.
Our work study this problem across decades of historical broadcasts, where the same event type appears under changing visual conditions.
%
%
One straightforward approach is to adapt RoTTA~\cite{yuan2023robust} to PES and use its category-balanced memory to replay both event-containing and background clips.
Yet, even an event-containing clip consists mostly of background frames~\cite{hong2022spotting}, so balancing clips can still leave the frame-level training signal dominated by background.
Our adaptation of RoTTA for precise event spotting, which we call RoTTA-Spot, underperforms compared to the unadapted source model under continuous adaptation on an historical World Cup dataset.

Motivated by these findings, we propose SpoTTA, a robust, source-free practical test-time adaptation method for precise event spotting under continual domain shift which introduces three components: 
(1) a confidence-gated action-only memory that concentrates self-training on sparse events, preventing background frames from dominating the adaptation signal, 
(2) an adaptive source-free batch-normalization statistics tether (i.e., an elastic rope) that limits normalization drift, and
(3) a drift-adaptive exponential moving average scheduler that adjusts teacher updates in response to distribution shifts. 
Under continuous adaptation on HistWC, SpoTTA outperforms the unadapted source model on all $15$ historical test tournaments, raising average tight mAP from $48.03$ to $52.02$.
%
Our contributions are:
\begin{enumerate}
    \item 
    We define the problem of practical test-time adaptation for precise event spotting, focusing on the challenges of \emph{continuous distribution shifts} and \emph{extreme event sparsity}.
    \item 
    We propose SpoTTA, a source-free test-time adaptation method that combines a confidence-gated action-clip memory bank, a source-statistics tether, and a drift-adaptive teacher update scheduler.
    \item 
    We evaluate SpoTTA across $15$ historical FIFA World Cup tournaments with naturally occurring distribution shifts, showing consistent improvements over the source model and existing TTA methods.
\end{enumerate}


    

%% file: sec/2_related.tex
\section{Related Work}
\label{sec:related}

\mysection{Precise Event Spotting (PES).}
PES localizes events at individual frames in long, untrimmed videos, with applications in football~\cite{giancola2018soccernet,deliege2021soccernetv2,xarles2023astra}, diving, skating, tennis, and floor exercise~\cite{xarles2024t,hong2022spotting,santra2025precise,shao2020finegym,hong2021video,xu2022finediving}.
Early approaches used pre-extracted frame features~\cite{giancola2018soccernet,giancola2021temporally,zhou2021feature,soares2022temporally}, while recent end-to-end methods jointly learn visual representations and temporal localization.
T-DEED~\cite{xarles2024t} uses multi-scale temporal modeling, whereas AdaSpot~\cite{xarles2026adaspot} allocates high-resolution processing to informative regions.
To address foreground--background imbalance, Santra et al.~\cite{santra2025precise} explore spatio-temporal refinement and contrastive learning, while E2E-Spot~\cite{hong2022spotting} increases foreground loss weights.
Building on E2E-Spot, SpoTTA addresses the complementary challenge of adapting precise event spotting to historical broadcasts with evolving visual distributions and sparse events.

\mysection{Test-Time Adaptation (TTA).}
TTA adapts pre-trained models to unlabeled target data during inference~\cite{li2016revisiting, wang2020tent}, commonly by adjusting normalization statistics~\cite{li2016revisiting, schneider2020improving, mirza2022norm, lim2023ttn, su2024unraveling} or minimizing prediction entropy~\cite{wang2020tent, niu2022efficient, niu2023towards}.
While these methods often assume independent samples from a stationary target distribution, real-world streams exhibit temporal correlations and evolving distributions~\cite{yuan2023robust, Gerin2024MultiStream}.
Practical TTA (PTTA) addresses these non-\emph{i.i.d.} conditions~\cite{yuan2023robust, wang2022continual, tomar2024unmixtns, gong2023sotta, hoang2024petta}.
For instance, CoTTA~\cite{wang2022continual} enforces teacher--student consistency across augmented inputs, while UnMix-TNS~\cite{tomar2024unmixtns} maintains similarity-aware normalization statistics.
However, PTTA methods are primarily evaluated on image classification benchmarks~\cite{hendrycks2019benchmarking, yuan2023robust, gong2022note}, which do not capture the extreme foreground--background imbalance of precise event spotting.
Video TTA has been explored for action recognition under synthetic corruptions~\cite{lin2023video, ST2ST} and temporal action localization using vision--language models, as in T3AL~\cite{liberatori2024test}.
Unlike these approaches, SpoTTA targets precise frame-level event spotting under continual distribution shifts, explicitly addressing temporal correlation and event sparsity.

\mysection{Memory-Augmented Adaptation.}
Memory-based PTTA mitigates forgetting in non-\emph{i.i.d.} streams by replaying selected target samples.
NOTE~\cite{gong2022note} uses prediction-balanced reservoir sampling, SoTTA~\cite{gong2023sotta} selects confident class-balanced samples, and RoTTA~\cite{yuan2023robust} additionally considers timeliness and uncertainty.
Other approaches prioritize prediction consistency~\cite{yu2024stamp}, sample diversity~\cite{alhuwaider2026gotta,lévy2026dancedetectclassifyevents}, or distributional coverage~\cite{cha2025snaplowlatencytesttimeadaptation,tseng2026poolenoughmulticlustermemory}.
Teacher--student frameworks complement memory replay through EMA-generated pseudo-labels, as in RoTTA~\cite{yuan2023robust} and ResiTTA~\cite{zhou2024resitta}, which additionally aligns target normalization statistics with their source values.
For video adaptation, MC-TTA~\cite{ModalityCollaborative} maintains teacher and student feature memories for multimodal prototype alignment.
However, these strategies do not explicitly address the extreme frame-level imbalance of precise event spotting, where even event-containing clips consist mostly of background~\cite{hong2022spotting}.
SpoTTA addresses this limitation through confidence-gated action memory, complemented by source-tethered normalization and drift-adaptive teacher updates to stabilize continual adaptation.

%% file: sec/3_method.tex
\section{Methodology}
\label{sec:method}

\subsection{Problem Definition}
\mysection{Precise Event Spotting (PES).}
PES aims to localize and classify events at exact timestamps in long, untrimmed video streams~\cite{Giancola_2025}.
We decompose a video stream in clips $\mathcal{V} = (x_1, x_2, \ldots)$, where $x_k$ denotes the $k$-th clip.
For $C$ event classes, each frame $j$ has a ground-truth label $y_{k,j}\in\{0,1,\ldots,C\}$, where $0$ denotes background and $c>0$ denotes an event of class $c$.
The model predicts frame-level class probabilities from which event timestamps and classes are extracted.
In this work, we focus on binary header spotting ($C=1$), with event probability $p_{k,j}\in[0,1]$.

\mysection{Practical Test-Time Adaptation for PES.}
%
Following RoTTA~\cite{yuan2023robust}, we consider a practical test-time adaptation (PTTA) setting in which a source-pretrained model adapts online to the continuous stream $\mathcal{V}$ of temporally correlated and unlabeled video clips $x_k$.
The stream spans successive target distributions $\mathcal{P}_\delta$, where $\delta$ indexes latent distributions whose transitions are unknown to the model.
These distributions can shift due to changes in visual conditions, camera viewpoints, and video quality.
Moreover, events are sparse relative to background frames, making unsupervised adaptation prone to background-dominated predictions. 
Our objective is to maintain accurate frame-level event spotting throughout the evolving stream, without access to source training data or target labels.

\subsection{SpoTTA overview}

SpoTTA builds on RoTTA~\cite{yuan2023robust}, a test-time adaptation (TTA) method designed for continually shifting input streams. We adapt it to precise event spotting, yielding a baseline we call RoTTA-Spot. RoTTA-Spot supplies the core adaptation components: a category-balanced sampling with timeliness and uncertainty (CSTU) memory, Robust Batch Normalization (RobustBN), and a teacher--student framework. The framework maintains a student with parameters $\theta_\mathcal{S}$ and an EMA teacher with parameters $\theta_\mathcal{T}$. The teacher produces pseudo-labels that supervise the student on memory samples, and its parameters are updated toward the student's after each adaptation step with EMA rate $\nu$.
However, applied directly to precise event spotting, RoTTA-Spot underperforms compared to the source model under continuous adaptation.

We attribute this degradation to two properties of the task. The first is \textit{event sparsity}: events occupy a tiny fraction of frames, so memory and pseudo-labels are dominated by background, and self-training reinforces this class. The second is \textit{visual drift}: the input distribution shifts over the stream, causing the teacher and the running normalization statistics to lag behind or diverge from the source. 

\begin{figure*}[!t]
    \centering
    \includegraphics[width=\textwidth]{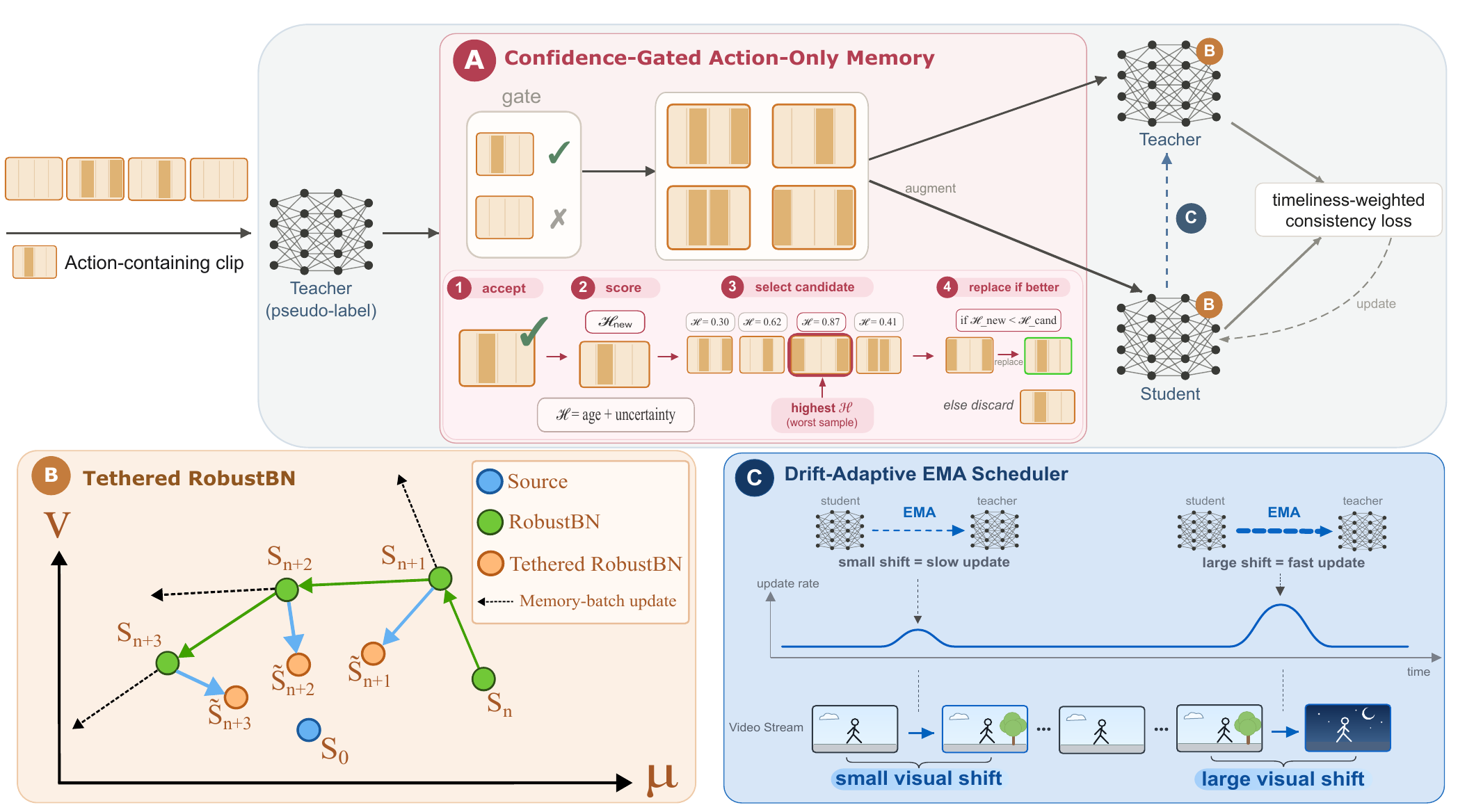}
    \caption{
    \textbf{SpoTTA Overview.}
    \textbf{(A):} Confidence gate admits clips containing at least one high-confidence event prediction into the action-only CSTU memory, concentrating self-training on sparse events (Section~\ref{sec:memory}). 
    \textbf{(B):} During adaptation, the source tether pulls the RobustBN running statistics $S_{n}$, $S_{n+1}$, $S_{n+2}, ...$ of both the student and teacher toward their frozen source values $S_0$, using a layer-specific strength $\rho_l$ (Section~\ref{sec:anchor}), resulting in source-tethered statistics used for normalization by $\widetilde{S}_n$.
    \textbf{(C):} After every $U$ admitted clips, the student is updated using augmented memory samples and a timeliness-weighted loss. A drift-adaptive EMA scheduler adjusts the teacher's update rate based on changes in normalization statistics relative to their recent history, without requiring knowledge of domain boundaries (Section~\ref{sec:ewas}).}

    \label{fig:SpoTTA}
\end{figure*}

To address these limitations, SpoTTA extends RoTTA-Spot with three components, each targeting these challenges (Figure~\ref{fig:SpoTTA}):
(1) a \textit{confidence-gated action-clip memory bank} that retains only clips with confident action predictions, concentrating self-training on sparse events;
(2) a \textit{source-statistics tether} that constrains the running normalization statistics toward their frozen source values, limiting the effects of \emph{visual drift} and \emph{event sparsity}; and
(3) a \textit{drift-adaptive teacher update scheduler} that adjusts the teacher's update rate $\nu$ in response to changes in the input distribution.

\subsection{Gated Action-Only Memory}
\label{sec:memory}

A clip in our stream spans roughly one hundred frames, of which at most a few depict an action. Even clips that contain an action are therefore dominated by background, and clips with no event yield pseudo-labels that are entirely background. To avoid filling the memory with such clips, SpoTTA admits a clip $x_k$ to the CSTU memory only if at least one of its frames has a predicted event probability $p_{k,j}$ at or above an event-confidence threshold $\tau$:

\begin{equation}
    \max_j p_{k,j} \geq \tau,
\end{equation}

The memory thus acts as an action-focused buffer: its entire capacity is devoted to clips predicted to contain events, which increases exposure to sparse events during self-training.

\paragraph{Memory-driven student update.}
The student is updated after every $U$ admitted clips, using augmented samples drawn from the memory, following the augmentation-driven robust training of RoTTA~\cite{yuan2023robust}.
We retain RoTTA's timeliness reweighting strategy, which scales each sample's contribution to the training loss according to its age in memory.

\subsection{Source-Tethered RobustBN}
\label{sec:anchor}


RobustBN~\cite{yuan2023robust} updates each BatchNorm layer's statistics using an exponential moving average (EMA) of incoming batch statistics at rate \(\alpha\), promoting steadier adaptation. However, even with filtering, these updates can accumulate and reflect changes in class proportions, making normalization sensitive to label shift, which causes RoTTA-Spot to collapse (Refer Section~\ref{sec:ablation}). Our goal is to adapt to changes in the input distribution while limiting this sensitivity and preserving source information. We therefore turn to recent TTA methods that combine source and target normalization statistics~\cite{lim2023ttn,su2024unraveling,zhou2024resitta}.
TEMA~\cite{su2024unraveling} introduces source-directed rectification to constrain divergence from the source statistics. Motivated by these complementary mechanisms, we combine RobustBN's gradual adaptation with TEMA's source-directed tethering, enabling normalization to track distributional changes while limiting drift from the source statistics. Specifically, we apply the tether to RobustBN's EMA target statistics in both the student and EMA teacher.
\paragraph{Source-tethered normalization statistics.} 
We denote the normalization statistics of the frozen source $s$ by $S_0$, and the intermediate statistics produced by RobustBN at adaptation step $n$ by $S_n$, and the resulting source-tethered statistics used for normalization by $\widetilde{S}_n$.
For each RobustBN layer $l$ and channel $c$, we retain the source's mean and variance $(\mu_{s,c}^{l},v_{s,c}^{l})$ from the model checkpoint. 
We also maintain target's (denoted as $t$) statistics $(\mu_{t,c}^{l},v_{t,c}^{l})$, and it is initialized with the source statistics $(\mu_{s,c}^{l},v_{s,c}^{l})$.

At adaptation step $n$, RobustBN produces the intermediate statistics $\widetilde{S}_n$ by updating the target statistics using the current memory-batch's (denoted as $b$) feature mean and variance as $(\mu_{b,c}^{l},v_{b,c}^{l})$:
\begin{align}
\mu_{t,c}^{l} 
&= (1-\alpha)\mu_{t,c}^{l, (n-1)}+\alpha\mu_{b,c}^{l}, 
\\
v_{t,c}^{l} &= (1-\alpha)v_{t,c}^{l, (n-1)}+\alpha v_{b,c}^{l}.
\end{align}
We then obtain the source-tethered statistics $S_n$ by mixing the intermediate statistics $\widetilde{S}_n$ with the frozen source statistics $S_0$, using a layer-specific source tether weight $\rho_l$:
\begin{align}
\tilde{\mu}_{c}^{l}
&= (1-\rho_l)\mu_{t,c}^{l}+\rho_l\mu_{s,c}^{l}, \\
\tilde{v}_{c}^{l}
&= (1-\rho_l)\tilde{v}_{t,c}^{l}+\rho_l v_{s,c}^{l}
 + \rho_l(1-\rho_l)
   \left(\tilde{\mu}_{t,c}^{l}-\mu_{s,c}^{l}\right)^2.
\end{align}
The updated target statistics
$(\tilde{\mu}_{t,c}^{l},\tilde{v}_{t,c}^{l})$
are stored as the target running statistics for the next adaptation step.

A larger $\rho_l$ gives the frozen source statistics greater influence
over normalization at layer $l$. 
This is intended to \emph{pull} the target normalization statistics towards the source statistics to limit normalization drift while still allowing the layer to incorporate target information.

To determine $\rho_l$, we approximate each channel's features as a
Gaussian distribution and measure the divergence between its target
and source statistics. 
The symmetric KL divergence for layer $l$, recorded during adaptation step $n-1$, is the sum across its $C_l$ channels:
\begin{equation}
g_l^{(n-1)}=\sum_{c=1}^{C_l}
D_{\mathrm{SKL}}\!\left(
\mathcal{N}(\mu_{s,c}^{l},v_{s,c}^{l}),
\mathcal{N}(
\mu_{t,c}^{l,(n-1)},
v_{t,c}^{l,(n-1)})
\right).
\end{equation}

We standardize the divergences across the RobustBN layers of both
networks and clamp the resulting z-scores $z_l^{(n-1)}$ to $[-1,1]$.
Each clamped z-score is mapped to a source weight
$\widetilde{\rho}_l^{(n)}$ for adaptation step $n$:
\begin{equation}
\widetilde{\rho}_l^{(n)}
= \frac{m}{2}(z_l^{(n-1)}+1),
\qquad m=0.5.
\end{equation}

From the second adaptation step onward, we smooth the mapped weights:
\begin{equation}
\rho_l^{(n)}
= 0.9\,\rho_l^{(n-1)}
+ 0.1\,\widetilde{\rho}_l^{(n)},
\qquad n \geq 2.
\end{equation}

Before the first adaptation step, all recorded divergences are initialized to zero, resulting in a z-score of zero for every layer. Consequently, the tether weight for every
layer at the first update is $\rho_l^{(1)}=m/2=0.25$.
The mapping allows layers with larger relative source--target
divergences to receive a stronger contribution from the source
statistics.

This conservative weighting is motivated by the sparsity of action
frames in the video stream. Although the memory prioritizes clips
with confident action predictions, most frames within those clips are
background. 
We therefore use the source statistics to \emph{pull} the normalization statistics of the layers with larger relative source--target divergences back to source statistics to prevent model collapse as the feature distribution changes.


\paragraph{Teacher-student tethering.}
The teacher's weights are an EMA of the student's, but its normalization statistics are not: each network estimates running statistics from its own forward passes, so the two drift independently. Tethering only the student would leave the teacher exposed to collapse, which matters because the teacher produces the pseudo-labels that drive memory admission and the targets the student is trained against. If its statistics drift toward the background-dominated target, its predictions collapse to background, the memory stops retaining action clips, and the student is optimized toward a collapsed teacher. We therefore tether both networks to the source.

\subsection{Drift-Adaptive EMA Scheduler}
\label{sec:ewas}
RoTTA-Spot updates its EMA teacher toward the student after every adaptation step at a fixed rate $\nu$. 
The rate $\nu$ sets how quickly the teacher absorbs new information, and since the teacher produces the pseudo-labels, it directly affects the quality of supervision. A small $\nu$ makes the teacher lag behind visual drift, so its pseudo-labels become stale. A large $\nu$ makes it follow noisy student updates, which destabilizes training. A single fixed $\nu$ therefore cannot balance (1) stable adaptation while the stream is stationary with (2) rapid response when it drifts. 

Prior work has used divergence between batch-normalization statistics
to guide test-time adaptation. Niloy et al. \cite{niloy2024effective} compare current and running statistics to detect domain changes and 
Shift-Aware \cite{grover2025shiftaware} adjusts its adaptation rate according to estimated shift severity. 

Building on these ideas, we use the memory-batch feature statistics to modulate the teacher's EMA rate $\nu$ according to how unusual the current drift is relative to recent history. We treat changes in feature statistics as a proxy for drift in the target distribution $\mathcal{P}_\delta$. 
At each model update, triggered after every $U$ admitted action clips, the teacher processes the unaugmented memory batch. 
For each RobustBN layer $l$ and channel $c$, we measure the Symmetric Kullback-Leibler (SKL) divergence between the current memory-batch feature statistics and the previous target running statistics. 
We average these divergences across the $C_l$ channels in the layer:
\begin{equation}
d_l = \frac{1}{C_l}\sum_{c=1}^{C_l}
D_{\mathrm{SKL}}\!\left(
\mathcal{N}(\mu_{b,c}^{l},v_{b,c}^{l}),
\mathcal{N}(\mu_{t,c}^{l},v_{t,c}^{l})
\right).
\end{equation}

Following the aggregation structure of
\cite{niloy2024effective}, we average the layer-wise divergences
across the teacher's $L$ RobustBN layers to obtain the global drift:
\begin{equation}
d = \frac{1}{L}\sum_{l=1}^{L} d_l.
\end{equation}

Rather than using $d$ directly, we standardize it against a running
baseline to measure how unusual the current drift is relative to
recent updates. We maintain exponential moving averages of the drift mean $\bar{d}$ and variance $\bar{v}$, updated at each step with rate $\gamma$:
\begin{align}
    \bar{d} &= (1 - \gamma)\,\bar{d} + \gamma\, d \\
    \bar{v} &= (1 - \gamma)\,\bar{v} + \gamma\,(d - \bar{d})^2
\end{align}

More over the z-score measures how many standard deviations the current drift lies from the recent average. 

\begin{equation}
    z = \frac{d - \bar{d}}{\sqrt{\bar{v}} + \epsilon}
\end{equation}

This is passed through a sigmoid to produce the effective EMA rate:
\begin{equation}
    \nu_{\text{eff}} = \nu_{\text{base}} + (\nu_{\text{max}} - \nu_{\text{base}}) \cdot \sigma\!\left(\kappa\,(z - z_{thresh})\right)
\end{equation}

where $\kappa$ controls the sigmoid steepness, $z_{thresh}$ is the z-score threshold, $\nu_{\text{base}}$ is the lower bound on the EMA update rate, and $\nu_{\text{max}}$ is the upper bound.

After the student is updated using the distillation loss, the
resulting rate updates the teacher parameters $\theta_\mathcal{T}$ towards
the updated student parameters $\theta_\mathcal{S}$:\begin{equation}
\theta_\mathcal{T}^{(n)} =
(1-\nu_{\mathrm{eff}})\theta_\mathcal{T}^{(n-1)}
+\nu_{\mathrm{eff}}\theta_\mathcal{S}^{(n-1)}.
\end{equation}

When the current drift is high relative to its recent history,
$\nu_{\mathrm{eff}}$ increases, allowing the teacher to blend in
student updates more quickly. As the drift becomes less unusual relative to its recent average, $\nu_{\mathrm{eff}}$ decreases toward $\nu_{\mathrm{base}}$. This provides a short-term adaptation boost in response to distribution shifts without requiring knowledge of domain boundaries.

%% file: sec/4_results.tex
\section{Experiments}

\subsection{Experimental Setup}

\mysection{Dataset.}
We evaluate SpoTTA on the Historical World Cup (HistWC) dataset. The HistWC finals evaluation set spans $18$ FIFA World Cup tournaments from $1990$ to $2023$ and contains $2{,}192$ timestamped header annotations following the consensus protocol of Peek et al.~\cite{peek2025consensus}. Unlike established TTA benchmarks that primarily rely on synthetic perturbations~\cite{hendrycks2019benchmarking,Houyon2023Online}, HistWC contains natural distribution shifts arising from changes in broadcast technology, environmental conditions and camera viewpoints, among others. This makes HistWC a realistic test bed for studying long-horizon adaptation under naturally changing distributions. Further dataset details are provided in the supplementary material.

\mysection{TTA Baselines.}
We compare SpoTTA against the unadapted source model and five other TTA baselines. TENT~\cite{wang2020tent} minimizes prediction entropy by updating batch-normalization affine parameters. TEMA~\cite{su2024unraveling} incorporates frozen source statistics into target normalization, while UnMix-TNS~\cite{tomar2024unmixtns} maintains separate normalization components to handle correlated test samples. CoTTA~\cite{wang2022continual} uses augmentation-averaged teacher predictions and stochastic restoration of source weights to limit error accumulation. 
RoTTA-Spot is our adaptation of RoTTA~\cite{yuan2023robust} to clip-based action spotting and serves as our direct baseline using the original RobustBN, a category-balanced CSTU memory, and teacher-student updates from RoTTA.
Further details on the baseline adaptations methods are provided in the supplementary material.

\mysection{Source Model.}
We leverage E2E-Spot~\cite{hong2022spotting} as the precise event spotting method, trained on footage from the $2019$ FIFA Women's World Cup (FWWC2019). The model performs binary frame-level classification, distinguishing headers from background. All adaptation methods share the same pre-trained source checkpoint and differ only in their test-time adaptation strategies.

\mysection{Evaluation Protocols.}
We evaluate all adaptation methods on the final matches of the $15$ previous World Cup tournaments from $2018$ to $1990$, containing $1{,}845$ timestamped header annotations, under two TTA protocols. (1) \textit{Continuous adaptation} processes the tournaments sequentially in reverse chronological order, without resetting the model nor its adaptation state between tournaments. This protocol evaluates long-horizon adaptation under successive natural distribution shifts. (2) \textit{Episodic adaptation} resets the model and all adaptation state to their initial source configuration before each tournament, evaluating adaptation to individual target distributions without accumulated cross-tournament updates. All methods follow a predict-then-adapt paradigm, which means that predictions for each incoming batch are produced before the model adapts on this batch, and the batch is not inferred a second time. Following~\cite{giancola2022soccernet}, we report per-tournament tight mean Average Precision (mAP), computed by integrating AP over temporal tolerance windows ranging from $1$ to $5$ seconds.

\mysection{Implementation Details.}
Videos are sampled at $2$ fps and we infer $100$-frame clips with $50$-frame overlap.
Incoming batches contain eight clips, except for CoTTA, which only uses four. 
Adaptation is done per world cup domain, which means batches only contains samples from a single distribution.
%
SpoTTA uses a CSTU memory containing up to eight clips and a confidence gate threshold of $\tau=0.7$.
Adaptation is triggered after every $U=2$ clips passing the confidence gate. 
Each adaptation update performs one Adam update on the student's BatchNorm affine parameters, with learning rate $10^{-3}$.
We use target-statistics momentum $\alpha=0.05$, cap the layer-wise tether strengths $\rho_l$ at $m=0.5$, and smooth them with update rate $0.1$.
For the teacher's EMA rate $\nu_{\mathrm{eff}}$, we set $\nu_{\mathrm{base}}=0.001$, $\nu_{\mathrm{max}}=0.02$, $\gamma=0.2$, $\kappa=10$, and $z_{thresh}=1$.
Experiments ran on a single NVIDIA GB10 GPU.

\subsection{Main Results}
\label{subsec:continuous}

\input{tab/main_results_continuous}

\input{tab/main_results_episodic}

\mysection{Continuous Adaptation.}
Table~\ref{tab:main_results_continuous} reports tight mAP when adaptation state is retained across tournaments processed from $2018$ to $1990$.
Under the continuous protocol, SpoTTA achieves the highest mean score of $52.02\pm0.15$ tight mAP, exceeding the source model ($48.03$) by $3.99$ points.
Overall, SpoTTA improves on the source in $13$ of the $15$ tournaments and achieves the best per-tournament score among all evaluated models in $10$ of them. 
CoTTA is the strongest competing baseline at $48.77$ mAP, followed by TEMA at $48.45$. Their gains over the source are modest ($+0.74$ and $+0.42$), while SpoTTA exceeds CoTTA by $3.26$ points. 
RoTTA-Spot and UnMix-TNS fall below the unadapted source model by $1.27$ and $2.04$ points, respectively. 
TENT exhibits the largest model collapse, averaging $7.66$ mAP and scoring zero on eight of the fifteen tournaments. 
We attribute this collapse to entropy minimization reinforcing the model's existing bias toward the background class in a background-dominated stream.
Furthermore, it can be observed that the gains vary substantially across tournaments. 
SpoTTA improves over the source by $12.19$ points on FWC1994 and $18.47$ points on FWC1990, while its smallest positive improvement is $1.12$ points on FWWC1991. However, it falls below the source on FWC2014 ($-2.77$) and FWWC2011 ($-3.13$), showing that its overall advantage does not extend to every target tournament.

\mysection{Episodic Adaptation}\label{subsec:episodic}
Table~\ref{tab:main_results_episodic} reports tight mAP when the model and adaptation state are reset to the source configuration before each tournament.
Under episodic adaptation, SpoTTA achieves the highest mean score of $48.90\pm0.04$ tight mAP, exceeding TEMA ($48.25$) and the source model ($48.03$) by $0.65$ and $0.87$ points, respectively. 
RoTTA-Spot improves slightly compared to its continuous counterpart, reaching $47.02$ mAP, while UnMix-TNS changes a little at $46.27$. 
CoTTA drops from $48.77$ to $45.60$ mAP under reset, which may explain how its slow mean-teacher and stochastic restoration framework may have been benefiting from a longer stream to distill a stable target, which the episodic protocol limits. 
TENT improves substantially, from $7.66$ to $40.38$ mAP, but remains $7.65$ points below the source. 
Resetting between the years gave TENT a complete model reset to escape model collapse, but it still remains $7.65$ points below the source. 
None of the methods achieves the highest score on every tournament: SpoTTA ranks first on five, TEMA on four, the unadapted source on five, and CoTTA on one. 
SpoTTA's average improvement over the source decreases from $3.99$ points continuously to $0.87$ episodically. 
This difference shows that retaining adaptation state across tournaments contributes substantially to its performance on the evaluated stream.

\subsection{Ablation Study}
\label{sec:ablation}

We isolate the contribution of each SpoTTA component by individually
disabling the action-only confidence gate, source tether, and
drift-adaptive EMA scheduler (Table~\ref{tab:ablation-summary}). 
The source model and RoTTA-Spot serve as reference baselines.
Under continuous adaptation, all three components contribute to performance, with the source tether having the largest impact
($-7.91$ mAP), followed by the action-only confidence gate ($-2.78$)
and adaptive EMA ($-2.02$). 
Together, they stabilize normalization, focus self-training on sparse events, and adapt teacher updates to distribution shifts.
Under episodic adaptation, their impact diminishes: the tether remains beneficial ($-1.37$), while removing adaptive EMA has
a negligible effect ($-0.01$), highlighting its importance
for long-term continuous adaptation instead.

\input{tab/ablation_summary}

\subsection{Performance by Domain Shift}
\label{sec:performance_by_shift}

We characterize each tournament using seven fine-grained shift axes, aggregated into a per-year score $s_y \in [0,7]$, to examine how distribution shifts relate to source degradation and adaptation gains. We divide the $15$ tournaments into Light, Medium, and Heavy shift groups using score terciles. Table~\ref{tab:buckets} compares SpoTTA against the source model under continuous and episodic adaptation, with detailed shift annotations provided in the supplementary material.

The source model's mean performance decreases from $51.65$ mAP in the Light group to $48.87$ and $43.57$ in the Medium and Heavy groups, respectively.
On the other hand, SpoTTA's gains increase with shift severity under both protocols. Continuous adaptation yields $+0.21$, $+4.58$, and $+7.20$ mAP for Light-, Medium-, and Heavily-shifted years, respectively, compared with $-0.28$, $+0.74$, and $+2.14$ under episodic adaptation. 
The scores of the Light group ($+0.21$ continuous and $-0.28$ episodic) is consistent with the fact that these tournaments are distributionally more similar to the 2019 source distribution along the shift axes, which leaves less distribution mismatch for SpoTTA to tackle.
Continuous adaptation substantially narrows the performance gap between the Light and Heavy group. The source model scores $51.65$ and $43.57$ mAP in these groups, respectively, whereas SpoTTA reaches $51.86$ and $50.77$. The gap therefore shrinks from $8.08$ to $1.09$ mAP, a reduction of approximately $86\%$.
Retaining adaptation state provides substantially larger gains for Medium and Heavy shifts, as illustrated by 1994 ($-0.25$ episodic vs.\ $+12.19$ continuous) and 1990 ($+4.14$ vs.\ $+18.47$). However, older tournaments occur later in the stream and exhibit overlapping shifts, preventing us from isolating the contribution of individual shift factors.

\input{tab/buckets}

%% file: tab/main_results_continuous.tex
\begin{table*}[ht]
    \centering
    \small
    \caption{\textbf{Continuous test-time adaptation on HistWC finals.}
    The source model is trained on FWWC2019 and achieves $57.9$ tight mAP on the source domain. 
    The $15$ test tournaments are processed in reverse chronological order, with adaptation state carried across tournaments. 
    Results are averaged over five seeds. 
    The best and second-best scores in each column are \textbf{bold} and \underline{underlined}, respectively.
    }
    \label{tab:main_results_continuous}
    \setlength{\tabcolsep}{2pt}
    \begin{tabular*}{\textwidth}{@{\extracolsep{\fill}}l*{16}{c}@{}}
        \toprule
        Method
            & 2018 & 2015 & 2014 & 2011 & 2010 & 2007 & 2006 & 2003
            & 2002 & 1999 & 1998 & 1995 & 1994 & 1991 & 1990 & \textbf{Mean} \\
        \midrule
        Source
            & 51.9 & 56.1 & \textbf{53.3} & \textbf{54.2}
            & 53.8 & 49.5 & 48.5 & \underline{48.4}
            & 43.5 & 46.3 & 41.9 & 37.9 & 40.6
            & \underline{57.0} & 37.6 & 48.03 \\
        TEMA \cite{su2024unraveling}
            & \textbf{54.7} & 56.2 & 49.7 & \underline{51.3} & \underline{55.6} & \underline{51.4} & \underline{49.2} & 47.4
            & 44.1 & \textbf{50.0} & 39.5 & 39.2 & 44.9 & 54.1 & 39.6 & 48.45{\tiny$\pm$0.00} \\
        CoTTA \cite{wang2022continual}
            & 49.8 & \underline{56.5} & 49.6 & 50.5 & 51.1 & 47.5 & 45.8 & 46.9
            & \textbf{48.3} & \underline{49.3} & \underline{43.9} & \underline{42.0}
            & \underline{48.0} & 54.2 & \underline{48.1} & \underline{48.77{\tiny$\pm$0.16}} \\
        UnMix-TNS \cite{tomar2024unmixtns}
            & 48.7 & 54.3 & \underline{51.1} & 50.6 & 52.4 & 50.3 & 45.9 & 46.8
            & 39.3 & 46.2 & 40.0 & 35.4 & 40.0 & 53.7 & 35.2 & 45.99{\tiny$\pm$0.77} \\
        RoTTA-Spot \cite{yuan2023robust}
            & 53.5 & 53.8 & 48.5 & 50.3 & 52.8 & 50.8 & 48.2 & 44.2
            & 41.7 & 47.7 & 40.9 & 36.8 & 43.3 & 51.6 & 37.3 & 46.76{\tiny$\pm$0.15} \\
        TENT \cite{wang2020tent}
            & 44.2 & 32.1 & 7.4 & 9.1 & 4.0 & 0.0 & 9.1 & 0.0
            & 9.1 & 0.0 & 0.0 & 0.0 & 0.0 & 0.0 & 0.0 & 7.66{\tiny$\pm$0.00} \\
        \midrule
        SpoTTA (Ours)
            & \underline{54.4} & \textbf{58.0} & 50.5 & 51.1
            & \textbf{56.8} & \textbf{51.9} & \textbf{51.4} & \textbf{51.0}
            & \underline{48.0} & 48.7 & \textbf{47.0} & \textbf{44.7}
            & \textbf{52.8} & \textbf{58.1} & \textbf{56.1} & \textbf{52.02{\tiny$\pm$0.15}} \\
        \bottomrule
    \end{tabular*}
\end{table*}

%% file: tab/main_results_episodic.tex
\begin{table*}[ht]
    \centering
    \small
    \caption{
    \textbf{Episodic test-time adaptation on HistWC finals.}
    The source model is trained on FWWC2019 and achieves $57.9$ tight mAP on the source domain. 
    The model and adaptation state are reset to their initial source configuration before each of the 15 test
    tournaments. 
    Results are averaged over five seeds. 
    The best and second-best scores in each column are \textbf{bold} and \underline{underlined}, respectively.
    }
    \label{tab:main_results_episodic}
    \setlength{\tabcolsep}{2pt}
    \begin{tabular*}{\textwidth}{@{\extracolsep{\fill}}l*{16}{c}@{}}
        \toprule
        Method
            & 2018 & 2015 & 2014 & 2011 & 2010 & 2007 & 2006 & 2003
            & 2002 & 1999 & 1998 & 1995 & 1994 & 1991 & 1990 & \textbf{Mean} \\
        \midrule
        Source
            & 51.9 & 56.1 & \textbf{53.3} & \textbf{54.2}
            & 53.8 & 49.5 & \textbf{48.5} & \textbf{48.4}
            & 43.5 & 46.3 & \underline{41.9} & 37.9
            & 40.6 & \textbf{57.0} & 37.6 & 48.03 \\
        TEMA \cite{su2024unraveling}
            & \textbf{54.7} & \underline{56.8} & 50.4 & 51.8
            & \underline{55.4} & \textbf{50.6} & \underline{48.4} & 46.2
            & 45.0 & \textbf{49.3} & 40.2 & 37.3
            & \textbf{44.3} & 53.7 & 39.7 & \underline{48.25{\tiny$\pm$0.00}} \\
        CoTTA \cite{wang2022continual}
            & 49.8 & 56.1 & 48.3 & 48.1
            & 50.6 & 48.9 & 42.7 & 43.1
            & \underline{45.1} & 45.9 & 35.0 & 37.2
            & 40.7 & 50.7 & \textbf{41.9} & 45.60{\tiny$\pm$0.12} \\
        UnMix-TNS \cite{tomar2024unmixtns}
            & 48.7 & 54.4 & \underline{51.2} & 50.2
            & 53.2 & \underline{50.0} & 46.0 & 46.2
            & 40.8 & 45.8 & 39.5 & \underline{38.2}
            & 38.7 & \underline{54.6} & 36.8 & 46.27{\tiny$\pm$1.47} \\
        RoTTA-Spot \cite{yuan2023robust}
            & 53.5 & 55.4 & 47.4 & 52.8
            & 52.7 & 49.4 & 46.4 & 44.7
            & 44.2 & 47.0 & 41.8 & 36.7
            & \underline{41.4} & 54.2 & 37.9 & 47.02{\tiny$\pm$0.09} \\
        TENT \cite{wang2020tent}
            & 44.2 & 53.3 & 40.6 & 39.3
            & 46.8 & 41.6 & 38.7 & 39.2
            & 42.1 & 40.4 & 33.9 & 37.9
            & 34.3 & 43.3 & 30.2 & 40.38{\tiny$\pm$0.00} \\
        \midrule
        SpoTTA (Ours)
            & \underline{54.4} & \textbf{57.6} & 49.4 & \underline{53.2}
            & \textbf{57.6} & 47.5 & 48.2 & \underline{47.6}
            & \textbf{46.9} & \underline{49.1} & \textbf{43.9} & \textbf{43.1}
            & 40.3 & 53.0 & \underline{41.8} & \textbf{48.90{\tiny$\pm$0.04}} \\
        \bottomrule
    \end{tabular*}
\end{table*}

%% file: tab/ablation_summary.tex
\begin{table}[t]
  \centering
  \caption{\textbf{SpoTTA ablation study}: mean tight mAP (\%) over 2018--1990 under continuous and episodic adaptation. Each leave-one-out row removes a single component from the full SpoTTA configuration. $\pm$ denotes the standard deviation over 5 seeds.}
  \label{tab:ablation-summary}
  \resizebox{\linewidth}{!}{
  \begin{tabular}{lcc}
    \toprule
    Configuration & Continuous & Episodic \\
    \midrule
    Source & $48.03$ & $48.03$ \\
    RoTTA-Spot & $46.76 \pm 0.15$ & $47.02 \pm 0.09$ \\
    \midrule
    SpoTTA w/o Gate & $49.24 \pm 0.24$ & $48.07 \pm 0.10$ \\
    SpoTTA w/o Tether & $44.11 \pm 0.98$ & $47.53 \pm 0.01$ \\
    SpoTTA w/o Adaptive EMA & $50.00 \pm 0.26$ & $48.89 \pm 0.03$ \\
    \midrule
    SpoTTA & $\boldsymbol{52.02 \pm 0.15}$ & $\boldsymbol{48.90 \pm 0.04}$ \\
    \bottomrule
  \end{tabular}
  }
\end{table}

%% file: tab/buckets.tex
\begin{table}[t]
    \centering
    \small
    \caption{\textbf{Per-year tight mAP by shift severity.}
    Light, Medium, and Heavy groups correspond to terciles of the per-year shift score $s_y \in [0,7]$, which aggregates seven shift axes. 
    Icons denote gender (\faMars), floodlit broadcasts (\faMoon), shading or rain (\faSun), alternate broadcasts (\faVideo, shown when AB $\geq 5$), viewpoint (\faSearch, covering camera distance and elevation), and temporal footage degradation (\faClock).
    Small signed values beside the SpoTTA scores indicate changes from Source in mAP points. 
    Mean rows average the years in each group.
    All scores are averaged over five seeds.}
    \label{tab:buckets}
    \setlength{\tabcolsep}{2.5pt}
\begin{tabular}{clccccc}
    \toprule
    & Year & Shifts & $s_y$ & Source
    & Continuous & Episodic \\
    \midrule

    \multirow{6}{*}{\rotatebox[origin=c]{90}{Light ($N=5$)}}
        & 2015 & \faSun\faVideo & 1.43 & 56.13
        & 58.04\,{\tiny\pos{$+1.91$}}
        & 57.58\,{\tiny\pos{$+1.45$}} \\
        & 2011 & \faMoon\faSearch & 1.58 & 54.20
        & 51.07\,{\tiny\negd{$-3.13$}}
        & 53.23\,{\tiny\negd{$-0.97$}} \\
        & 2014 & \faMars\faSun\faSearch & 2.01 & 53.25
        & 50.48\,{\tiny\negd{$-2.77$}}
        & 49.39\,{\tiny\negd{$-3.86$}} \\
        & 2003 & \faSun\faSearch\faClock & 2.25 & 48.35
        & 51.04\,{\tiny\pos{$+2.69$}}
        & 47.61\,{\tiny\negd{$-0.74$}} \\
        & 1999 & \faVideo\faSearch\faClock & 2.47 & 46.33
        & 48.69\,{\tiny\pos{$+2.36$}}
        & 49.06\,{\tiny\pos{$+2.73$}} \\
        & \textit{Mean} & & & \textbf{51.65}
        & \textbf{51.86}\,{\tiny\pos{$\mathbf{+0.21}$}}
        & \textbf{51.37}\,{\tiny\negd{$\mathbf{-0.28}$}} \\
    \midrule

    \multirow{6}{*}{\rotatebox[origin=c]{90}{Medium ($N=5$)}}
        & 2006 & \faMars\faSearch\faClock & 2.53 & 48.52
        & 51.38\,{\tiny\pos{$+2.86$}}
        & 48.24\,{\tiny\negd{$-0.28$}} \\
        & 2018 & \faMars\faSearch & 2.59 & 51.94
        & 54.43\,{\tiny\pos{$+2.49$}}
        & 54.43\,{\tiny\pos{$+2.49$}} \\
        & 2007 & \faMoon\faSearch\faClock & 2.66 & 49.51
        & 51.86\,{\tiny\pos{$+2.35$}}
        & 47.49\,{\tiny\negd{$-2.02$}} \\
        & 2010 & \faMars\faMoon\faVideo\faClock & 2.79 & 53.79
        & 56.79\,{\tiny\pos{$+3.00$}}
        & 57.56\,{\tiny\pos{$+3.77$}} \\
        & 1994 & \faMars\faSearch\faClock & 3.21 & 40.58
        & 52.77\,{\tiny\pos{$+12.19$}}
        & 40.33\,{\tiny\negd{$-0.25$}} \\
        & \textit{Mean} & & & \textbf{48.87}
        & \textbf{53.45}\,{\tiny\pos{$\mathbf{+4.58}$}}
        & \textbf{49.61}\,{\tiny\pos{$\mathbf{+0.74}$}} \\
    \midrule

    \multirow{6}{*}{\rotatebox[origin=c]{90}{Heavy ($N=5$)}}
        & 1995 & \faSun\faVideo\faSearch\faClock & 4.06 & 37.89
        & 44.67\,{\tiny\pos{$+6.78$}}
        & 43.12\,{\tiny\pos{$+5.23$}} \\
        & 1998 & \faMars\faVideo\faSearch\faClock & 4.14 & 41.85
        & 47.01\,{\tiny\pos{$+5.16$}}
        & 43.85\,{\tiny\pos{$+2.00$}} \\
        & 1991 & \faMoon\faVideo\faSearch\faClock & 4.35 & 56.96
        & 58.08\,{\tiny\pos{$+1.12$}}
        & 52.95\,{\tiny\negd{$-4.01$}} \\
        & 2002 & \faMars\faMoon\faVideo\faSearch\faClock & 4.59 & 43.50
        & 47.97\,{\tiny\pos{$+4.47$}}
        & 46.86\,{\tiny\pos{$+3.36$}} \\
        & 1990 & \faMars\faMoon\faVideo\faSearch\faClock & 4.61 & 37.64
        & 56.11\,{\tiny\pos{$+18.47$}}
        & 41.78\,{\tiny\pos{$+4.14$}} \\
        & \textit{Mean} & & & \textbf{43.57}
        & \textbf{50.77}\,{\tiny\pos{$\mathbf{+7.20}$}}
        & \textbf{45.71}\,{\tiny\pos{$\mathbf{+2.14}$}} \\
    \bottomrule
\end{tabular}%
\end{table}

%% file: sec/5_conclusion.tex
\section{Conclusion}
\label{sec:conclusion}

We introduced \textbf{SpoTTA}, a source-free method for practical test-time adaptation of precise event spotting models under visual distribution shifts.
SpoTTA focuses self-training on sparse events  through a confidence-gated action-only memory, limits normalization drift through source-statistics tethering, and adapts teacher updates to distribution changes.

We evaluated SpoTTA on HistWC, a dataset of historical football broadcasts exhibiting naturally occurring distribution shifts.
Under continuous adaptation, SpoTTA improved average tight mAP from $48.03$ to $52.02$, outperforming the source model on $13$ of $15$ tournaments.
Episodic resets reduced performance to $48.90$, highlighting the benefits of retaining adaptation state accross the continually shifting domains.
Ablations identified source tethering as the most influential component.
The domain-shift analysis shows that SpoTTA narrows the performance gap between Light and Heavy shifts from $8.08$ to $1.09$ mAP, demonstrating greater robustness across historical broadcast conditions.
Future work will investigate multiple event classes and different stream orders.

%% file: sec/X_suppl.tex
\clearpage
\setcounter{page}{1}
\maketitlesupplementary

\section{Dataset}
\label{supp:dataset}

\subsection{FWWC2019 Dataset (Source Distribution)}
\label{supp:source-dataset}
The FWWC2019 dataset, annotated and introduced by \cite{giancola2023towards}, provides the source data for training E2E-Spot, using broadcast footage from the 2019 FIFA Women's World Cup.
Its training split comprises $39$ games covering $3{,}896.6$
minutes and containing $4{,}088$ annotated headers.
The validation split contains $5$ games, $542.5$ minutes of footage, and $668$ annotated headers.
The test split contains $1$ game, $99$ minutes of footage, and $137$ annotated headers.
Header densities are $1.05$, $1.23$, $1.38$ events per minute for train, validation, and test splits, respectively.

\subsection{HistWC Dataset (Target Distribution)}
The FIFA HistWC target dataset comprises $18$ World Cup tournaments spanning $33$ years ($1990$--$2023$) and contains $2{,}192$ timestamped header annotations following the consensus protocol of Peek et al.~\cite{peek2025consensus}.
Each tournament is represented by its final match only.
For our adaptation experiments, we use a target stream of $15$ tournaments in reverse chronological order, from $2018$ to $1990$, containing $1{,}845$ annotated headers.

\noindent\textbf{Annotation Protocol.}
Annotation followed the consensus framework of Peek et al.~\cite{peek2025consensus}, adopting their operational definition of a header as a ``head-to-ball contact where the player makes a deliberate movement to redirect the trajectory of the ball.'' Labeling was carried out by a group of annotators trained on the consensus \cite{peek2025consensus} for consistency.

\noindent\textbf{Statistics.}
Table~\ref{tab:HistWCStats} summarizes the composition of HistWC across all $18$ tournaments.
Drawn from FIFA's historical World Cup archives, these finals comprise $43$ video files containing $51$ playing intervals, totaling $32.5$ hours of annotated playing time with $2{,}192$ header events.
Footage from 1990--1999 uses a $4{:}3$ display aspect ratio, while 2002 onward uses $16{:}9$, with 2003 as an exception: its first half uses $16{:}9$, while its second half and Golden-Goal extra period use $4{:}3$. 
These aspect ratios are preserved across the 224p and 1080p versions.
Annotated playing time ranges from $81.1$ to $141.3$ minutes per final, with $82$--$180$ headers and densities of $0.80$--$2.18$ events per minute.
The 15 finals from 2018 to 1990 form the target stream used in our adaptation experiments.

\begin{table*}[t]
\centering
\caption{\textbf{HistWC finals statistics.}
Duration denotes annotated playing time in minutes, and density is the number of header events divided by that duration. The final row reports the number of distinct years, genders, and underlying aspect ratios, the sums for Duration and No.\ Events, and the aggregate density (total events / total duration).}
\label{tab:HistWCStats}
\setlength{\tabcolsep}{4.8pt}
\begin{tabular}{@{} c c c c c c @{}}
\toprule
\textbf{Year} & \textbf{Gender} & \textbf{Aspect ratio} & \textbf{Duration (mins)} & \textbf{No. Events} & \textbf{Density (event/min)} \\ \midrule
2023 & Women & $16{:}9$ & 104.6 & 84  & 0.80 \\
2022 & Men   & $16{:}9$ & 141.3 & 139 & 0.98 \\
2019 & Women & $16{:}9$ & 99.0  & 124 & 1.25 \\
2018 & Men   & $16{:}9$ & 98.5  & 118 & 1.20 \\
2015 & Women & $16{:}9$ & 94.3  & 122 & 1.29 \\
2014 & Men   & $16{:}9$ & 129.0 & 133 & 1.03 \\
2011 & Women & $16{:}9$ & 125.2 & 143 & 1.14 \\
2010 & Men   & $16{:}9$ & 129.5 & 127 & 0.98 \\
2007 & Women & $16{:}9$ & 94.7  & 107 & 1.13 \\
2006 & Men   & $16{:}9$ & 122.0 & 111 & 0.91 \\
2003 & Women & Mixed    & 102.8 & 100 & 0.97 \\
2002 & Men   & $16{:}9$ & 94.7  & 119 & 1.26 \\
1999 & Women & $4{:}3$  & 122.2 & 180 & 1.47 \\
1998 & Men   & $4{:}3$  & 97.1  & 99  & 1.02 \\
1995 & Women & $4{:}3$  & 95.4  & 100 & 1.05 \\
1994 & Men   & $4{:}3$  & 123.5 & 127 & 1.03 \\
1991 & Women & $4{:}3$  & 81.1  & 177 & 2.18 \\
1990 & Men   & $4{:}3$  & 94.3  & 82  & 0.87 \\ \midrule
\textbf{18} & \textbf{2} & \textbf{2} & \textbf{1949.1} & \textbf{2192} & \textbf{1.12} \\ \bottomrule
\end{tabular}%
\end{table*}

\subsection{HistWC in Context}

To place HistWC within the existing landscape of distribution shifts, Table~\ref{tab:TTA_benchmarks} compares it against a diverse set of established adaptation benchmarks.

For $i.i.d.$ streams, we include Digits~\cite{netzer2011reading} for cross-dataset representation shifts and the synthetic corruption sets ImageNet-C and CIFAR-10/100-C~\cite{hendrycks2019benchmarking}. Other benchmarks include Office-Home~\cite{venkateswara2017deep} for visual-style variation and VisDA-C~\cite{peng2017visda} for the synthetic-to-real gap, while KITTI-C~\cite{geiger2012we} addresses driving under synthetic noise. 

For non-$i.i.d.$ streams, we include the CCC benchmark from RDumb~\cite{pu2023rdumb} for continuous transitions, the RoTTA framework~\cite{yuan2023robust} for correlative label shifts, the HARTH dataset~\cite{harth_779} under the non-$i.i.d.$ setup of NOTE~\cite{gong2022note}, and the ITD benchmark from ADVMEM~\cite{alhuwaider2025advmem}. 
Video action recognition is represented by the corrupted UCF101, SSv2, and Kinetics400 sets from ViTTA~\cite{lin2023vitta}, while SoccerNet-v2~\cite{deliege2021soccernetv2} is the standard for broadcast precise event spotting. 
As SoccerNet-v2 predominantly features men's professional leagues, it cannot evaluate gender shift, and its narrow three-year window (2014--2017) doesn't help with studying long-term evolutionary shift.

In contrast, HistWC introduces a comprehensive natural \textit{temporal} shift drawn from over three decades of broadcast history (1990--2023) and includes both men's and women's matches for a cross-gender shift.
It also captures temporal degradation of footage like chroma subsampling, color bleed, and unstable white balance. 
By leveraging real technological and athletic evolution rather than simulated noise, HistWC provides a unique benchmark for evaluating how decades of distribution shift affect precise event spotting. HistWC therefore poses a concrete question: \emph{using a model trained on modern, high-quality, densely annotated football footage to spot actions, how does it perform on older, lower-quality footage from past decades, and when it underperforms, how can it be adapted to spot actions better with no labels?}

\begin{table*}[t]
\centering
\caption{Comparison of TTA benchmarks. The ``Stream'' column distinguishes independent samples ($i.i.d.$) from correlated sequences (non-$i.i.d.$).}
\label{tab:TTA_benchmarks}
\setlength{\tabcolsep}{5pt}
\begin{tabular}{@{} l l c l l c l @{}}
\toprule
\textbf{Name} & \textbf{Stream} & \textbf{Mod.} & \textbf{Task} & \textbf{Shift} & \textbf{Samples} & \textbf{Domain} \\ \midrule
Digits \cite{netzer2011reading}             & $i.i.d.$     & IMG & Cls.       & Cross-data       & $\sim$100K & Digits \\
Office-Home \cite{venkateswara2017deep}     & $i.i.d.$     & IMG & Cls.       & Cross-style      & 15,588     & Objects \\
VisDA-C \cite{peng2017visda}                & $i.i.d.$     & IMG & Cls.       & Syn-to-Real      & $\sim$280K & Objects \\
ImageNet-C \cite{hendrycks2019benchmarking} & $i.i.d.$     & IMG & Cls.       & 15 Syn.          & 3.75M      & General \\
CIFAR-10/100-C \cite{hendrycks2019benchmarking} & $i.i.d.$ & IMG & Cls.       & 15 Syn.          & 750K       & General \\
KITTI-C \cite{geiger2012we}                 & $i.i.d.$     & IMG & Detect.    & 15 Syn.          & $\sim$7.5K & Driving \\ \midrule
HARTH \cite{harth_779}                      & non-$i.i.d.$   & IMU & Cls.       & Temporal         & $\sim$15K  & Human Act. \\
CCC (RDumb) \cite{pu2023rdumb}              & non-$i.i.d.$ & IMG & Cls.       & Cont. Math       & Var.       & General \\
DomainNet (PTTA) \cite{yuan2023robust}      & non-$i.i.d.$ & IMG & Cls.       & Dirichlet LS     & $\sim$10K  & General \\
ITD \cite{alhuwaider2025advmem}             & non-$i.i.d.$   & VID & Tracking   & Temporal Dyn.    & $\sim$1K   & Natural \\
UCF101-C \cite{lin2023vitta}                & non-$i.i.d.$   & VID & Act. Rec.  & ViTTA Corr.      & 13,320     & General \\
SSv2-C \cite{lin2023vitta}                  & non-$i.i.d.$   & VID & Act. Rec.  & ViTTA Corr.      & $\sim$24K  & Human-Obj \\
Kinetics400-C \cite{lin2023vitta}           & non-$i.i.d.$   & VID & Act. Rec.  & ViTTA Corr.      & $\sim$20K  & General \\
\midrule
\textbf{HistWC (Ours)} & \textbf{non-$i.i.d.$} & \textbf{VID} & \textbf{Act. Spot.} & \textbf{Historical} & \textbf{2,192} & \textbf{Soccer} \\ \bottomrule
\end{tabular}%
\end{table*}

\subsection{Visual Distribution Shifts}
\label{supp:visual-shifts}

HistWC exhibits natural visual distribution shift relative to the FWWC2019 source domain, where $G = W$, $Fl = D$, $Sh = 0$, $AB = 2$, $D = 5$, and $E = 5$.
We characterize these shifts through seven fine-grained annotation axes.

\noindent\textbf{\faClock\ Temporal footage degradation.}
Broadcast technology has evolved considerably over the past three decades. 
Footage from 1990 through 2003 was captured at $4{:}3$ with the desaturated colors characteristic of analog broadcast hardware, and later years progressively transition to digital HD by 2011. 
We use the calendar distance between a target tournament $y$ and the 2019 source tournament as a proxy for technological changes in broadcast hardware, including chroma subsampling, color bleeding, etc.
The resulting domain gap is gradual rather than binary, which distinguishes HistWC from benchmarks that apply synthetic corruptions at discrete severity levels.
We normalize the calendar distance by the maximum gap of 29 years (1990--2019), as shown in Eq.~\eqref{eq:shift-temporal}.
The icon is displayed for tournaments preceding 2011 ($y<2011$).

\begin{equation}
    \label{eq:shift-temporal}
    s_{\faClock} = \frac{2019 - y}{29}
\end{equation}

\noindent\textbf{\faMars\ Gender.}
World Cups follow a four-year cycle in which even years host the men's tournament and the following odd years host the women's. Although the mechanics of heading are similar across genders, differences in player appearance and broadcast
conventions introduce visual distribution shifts relative
to the women's football footage used for source training.
We annotate the tournament category as
$G_y \in \{W,M\}$, distinguishing women's (W) and
men's (M) tournaments.
Equation~\eqref{eq:shift-gender} assigns a score of 1 to men's tournaments and 0 to women's tournaments.

\begin{equation}
    \label{eq:shift-gender}
    s_{\faMars} = \mathbf{1}[G_y = M]
\end{equation}

\noindent\textbf{\faMoon\ Broadcast lighting.}
Pitch appearance varies with lighting conditions, including daylight and artificial stadium floodlighting. 
These conditions affect the illumination, color distribution, and contrast of the footage.
We distinguish daylight (D) from floodlit (F) broadcasts, denoted by $Fl_y \in \{D,F\}$.
Equation~\eqref{eq:shift-lighting} assigns a score of 1 to floodlit broadcasts and 0 to daylight broadcasts.

\begin{equation}
    \label{eq:shift-lighting}
    s_{\faMoon} = \mathbf{1}[\text{Fl}_y = F]
\end{equation}

\noindent\textbf{\faSun\ Environmental shading.}
Unlike prior TTA benchmarks that simulate environmental conditions through synthetic corruptions~\cite{hendrycks2019benchmarking}, HistWC instead captures naturally occurring conditions, such as harsh sunlight casting half the pitch in shadow, stadium floodlighting, or rain. These alter color distributions and contrast in ways difficult to replicate artificially.
We annotate pitch shading and weather conditions using
$Sh_y \in \{0,1,2,3\}$, where 0 denotes no shading,
1 mild shading, 2 strong shading, and 3 rain.
We normalize this rating to obtain the shading score in Eq.~\eqref{eq:shift-shading}.

\begin{equation}
    \label{eq:shift-shading}
    s_{\faSun} = \frac{\text{Sh}_y}{3}
\end{equation}

\noindent\textbf{\faSearch\ Camera distance and elevation.}
Broadcast camera conventions have also evolved over time, introducing variations in camera distance and elevation. 
Such camera-geometry shifts are known to degrade models \cite{klinghoffer2023towards}.
We annotate camera distance $D_y \in \{1,\ldots,5\}$
and camera elevation $E_y \in \{1,\ldots,5\}$ separately. 
A rating of 1 denotes a close camera or low elevation,
respectively, while 5 denotes the configuration most
similar to the 2019 source broadcast, which had a far camera and high elevation.
Equation~\eqref{eq:shift-viewpoint} combines the normalized distance and elevation scores, with larger values indicating greater differences from the source viewpoint.
Both axes are represented by the same viewpoint icon.

\begin{equation}
    \label{eq:shift-viewpoint}
    s_{\faSearch} = \frac{5 - D_y}{4} \;+\; \frac{5 - E_y}{4}
\end{equation}

\noindent\textbf{\faVideo\ Alternate broadcasts.}
Some tournaments frequently cut to alternate camera angles, producing viewpoints rarely encountered in the 2019 source training data.
We denote by $AB_y \in \mathbb{N}_0$ the number of
annotated headers captured by cameras other than the
standard middle broadcast camera. 
These include close-up, high-corner, behind-goal, and low-sideline
cameras. 
We normalize this count by the maximum observed count of 39, recorded in the 2002 tournament, as shown in Eq.~\eqref{eq:shift-alternate}.
The icon is displayed when $AB_y \geq 5$.

\begin{equation}
    \label{eq:shift-alternate}
    s_{\faVideo} = \frac{\text{AB}_y}{\max_{y'} \text{AB}_{y'}}
\end{equation}


\mysection{Quantifying distribution shifts.}
We aggregate these dimensions into a single per-tournament shift score used throughout our analysis.
We normalize each of the seven annotation axes to $[0,1]$.
Camera distance and elevation contribute separately, giving
the combined viewpoint score a range of $[0,2]$, while each
of the other five shift scores ranges from $0$ to $1$.
Summing these six shift scores therefore yields a
per-tournament score $s_y \in [0,7]$:


\begin{equation}
    \label{eq:shift_score_main}
    s_y = \sum_{i \in [\faClock, \faMars, \faMoon, \faSun, \faSearch, \faVideo]} s_i
\end{equation}

Using terciles of the observed shift scores across the fifteen target tournaments, we partition the tournaments into Light ($s_y \leq 2.47$), Medium ($2.53 \leq s_y \leq 3.21$), and Heavy ($s_y \geq 4.06$) shift groups.
Table~\ref{tab:shift_annotations} brings together all seven shift axes and the resulting score for each target tournament.

\begin{table}[!t]
    \centering
    \small
    \caption{\textbf{Per-year visual shift annotations on HistWC.}
    \textit{G} indicates the tournament category (W for women and M for men); \textit{Fl} for broadcast lighting (D for daylight and F for floodlit); \textit{Sh} indicates pitch shading as $0$ (none), $1$ (mild), $2$ (strong), and $3$ for rain;
    \textit{AB} counts headers shown by a close-up, high-corner, behind-goal, or low-sideline camera; \textit{D} and \textit{E} rate camera distance and elevation from $1$ (close or low) to $5$ (closest to the camera and elevation of the $2019$ source broadcast).
    Eq.~\eqref{eq:shift_score_main} defines the combined shift score $s_y$.}
    \label{tab:shift_annotations}
    \setlength{\tabcolsep}{2.5pt}
    \begin{tabular*}{\columnwidth}{@{\extracolsep{\fill}}l*{7}{c}@{}}
        \toprule
        Year & G & Fl & Sh & AB & D & E & $s_y$ \\
        \midrule
        $2019$ & W & D & $0$ & $2$ & $5$ & $5$ & -- \\
        $2018$ & M & D & $0$ & $2$ & $2$ & $2$ & $2.59$ \\
        $2015$ & W & D & $2$ & $5$ & $4$ & $4$ & $1.43$ \\
        $2014$ & M & D & $1$ & $0$ & $4$ & $4$ & $2.01$ \\
        $2011$ & W & F & $0$ & $2$ & $4$ & $5$ & $1.58$ \\
        $2010$ & M & F & $0$ & $9$ & $4$ & $5$ & $2.79$ \\
        $2007$ & W & F & $0$ & $0$ & $2$ & $3$ & $2.66$ \\
        $2006$ & M & D & $0$ & $3$ & $3$ & $3$ & $2.53$ \\
        $2003$ & W & D & $2$ & $1$ & $3$ & $3$ & $2.25$ \\
        $2002$ & M & F & $0$ & $39$ & $3$ & $3$ & $4.59$ \\
        $1999$ & W & D & $0$ & $11$ & $2$ & $2$ & $2.47$ \\
        $1998$ & M & D & $0$ & $26$ & $1$ & $2$ & $4.14$ \\
        $1995$ & W & D & $3$ & $9$ & $1$ & $1$ & $4.06$ \\
        $1994$ & M & D & $0$ & $4$ & $2$ & $3$ & $3.21$ \\
        $1991$ & W & F & $0$ & $15$ & $1$ & $1$ & $4.35$ \\
        $1990$ & M & F & $0$ & $14$ & $2$ & $3$ & $4.61$ \\
        \bottomrule
    \end{tabular*}
\end{table}

\section{Baseline Adaptations to PES}
\label{sec:baseline-adapt}

We adapt five TTA baselines to E2E-Spot using the same
source checkpoint and input processing. 
All methods produce predictions for each incoming batch before adapting on that batch. 
Below, we describe the changes required for image-based TTA baselines to deal with video clips and frame-level predictions. 
The code and hyperparameters for all baselines will be made publicly
available in a GitHub repository with the camera-ready version.

\mysection{TENT~\cite{wang2020tent}}
updates BatchNorm affine parameters through entropy minimization. 
For precise event spotting, we average the entropy over all frame predictions in the incoming batch.

\mysection{TEMA~\cite{su2024unraveling}}
combines source and target
normalization statistics using layer-specific divergence. 
We apply it to both spatial 2D and temporal
3D BatchNorm layers. 
Our implementation initializes the target statistics from the source checkpoint. 
Each batch updates the target statistics for subsequent predictions while the source statistics and model parameters remain frozen.

\mysection{CoTTA~\cite{wang2022continual}}
uses teacher--student adaptation
with augmentation-averaged predictions and stochastic
restoration toward the source parameters. We compute its
distillation loss over frame-level predictions and augment
complete video clips.

\mysection{UnMix-TNS~\cite{tomar2024unmixtns}}
maintains multiple normalization components to accommodate different target distributions. 
We apply its component-based normalization to the backbone's spatial 2D and temporal 3D BatchNorm layers, retaining the frame-level spotting output.

\mysection{RoTTA-Spot~\cite{yuan2023robust}}
We adapt RoTTA by storing complete video clips in its CSTU memory. 
For memory balancing, a clip is assigned to the action category when
any frame is predicted as an action, and to background otherwise.
For clips with predicted actions, clip uncertainty is the minimum frame uncertainty among action-predicted frames. For clips where all of its frames were predicted background, it is the average frame uncertainty across the clip.
At each adaptation update, frame-level teacher predictions on the stored clips supervise the student. 
Unlike SpoTTA, RoTTA-Spot admits both action and background clips to the CSTU memory \emph{without} a confidence gate, uses a \emph{fixed} teacher EMA rate, and has \emph{no} source tether. RoTTA-Spot and SpoTTA use the same augmentation of stored clips.

\section{More Ablation Studies}

We analyze SpoTTA along the test stream and further examine the effects of the tether cap, memory size, confidence threshold, and tethering scope. 

Tables~\ref{tab:tether-cap}--\ref{tab:teacher-student-tether} report continuous tight mAP as the mean $\pm$ sample standard deviation over five seeds.
Speed is computed by dividing the annotated playing time of all fifteen target tournaments by their mean processing time on an NVIDIA GB10, including prediction and adaptation.
Peak memory is the largest peak CUDA allocation across the measured runs.

\subsection{Performance Along the Test Stream}
\label{sec:appendix-stream-performance}

Table~\ref{tab:rich_shifts_combined} reports per-tournament performance in reverse chronological order ($2018 \rightarrow 1990$), matching the order in which the models encounter the target domains.

\begin{table}[!ht]
    \centering
    \small
    \caption{\textbf{Per-year performance along the HistWC test stream.}
    Rows follow the test stream from $2018$ to $1990$.
    Scores are tight mAP (\%), averaged over five seeds.
    Small signed values show SpoTTA's change from Source in mAP points.}
    \label{tab:rich_shifts_combined}
    \setlength{\tabcolsep}{2.5pt}
    \begin{tabular*}{\columnwidth}{@{\extracolsep{\fill}}l*{3}{c}@{}}
        \toprule
        Year & Source & Continuous & Episodic \\
        \midrule
        $2018$ & $51.94$ & $54.43$\,{\tiny\pos{$+2.49$}} & $54.43$\,{\tiny\pos{$+2.49$}} \\
        $2015$ & $56.13$ & $58.04$\,{\tiny\pos{$+1.91$}} & $57.58$\,{\tiny\pos{$+1.45$}} \\
        $2014$ & $53.25$ & $50.48$\,{\tiny\negd{$-2.77$}} & $49.39$\,{\tiny\negd{$-3.86$}} \\
        $2011$ & $54.20$ & $51.07$\,{\tiny\negd{$-3.13$}} & $53.23$\,{\tiny\negd{$-0.97$}} \\
        $2010$ & $53.79$ & $56.79$\,{\tiny\pos{$+3.00$}} & $57.56$\,{\tiny\pos{$+3.77$}} \\
        $2007$ & $49.51$ & $51.86$\,{\tiny\pos{$+2.35$}} & $47.49$\,{\tiny\negd{$-2.02$}} \\
        $2006$ & $48.52$ & $51.38$\,{\tiny\pos{$+2.86$}} & $48.24$\,{\tiny\negd{$-0.28$}} \\
        $2003$ & $48.35$ & $51.04$\,{\tiny\pos{$+2.69$}} & $47.61$\,{\tiny\negd{$-0.74$}} \\
        $2002$ & $43.50$ & $47.97$\,{\tiny\pos{$+4.47$}} & $46.86$\,{\tiny\pos{$+3.36$}} \\
        $1999$ & $46.33$ & $48.69$\,{\tiny\pos{$+2.36$}} & $49.06$\,{\tiny\pos{$+2.73$}} \\
        $1998$ & $41.85$ & $47.01$\,{\tiny\pos{$+5.16$}} & $43.85$\,{\tiny\pos{$+2.00$}} \\
        $1995$ & $37.89$ & $44.67$\,{\tiny\pos{$+6.78$}} & $43.12$\,{\tiny\pos{$+5.23$}} \\
        $1994$ & $40.58$ & $52.77$\,{\tiny\pos{$+12.19$}} & $40.33$\,{\tiny\negd{$-0.25$}} \\
        $1991$ & $56.96$ & $58.08$\,{\tiny\pos{$+1.12$}} & $52.95$\,{\tiny\negd{$-4.01$}} \\
        $1990$ & $37.64$ & $56.11$\,{\tiny\pos{$+18.47$}} & $41.78$\,{\tiny\pos{$+4.14$}} \\
        \midrule
        \textbf{Avg.} & $\mathbf{48.03}$
            & $\mathbf{52.02}$\,{\tiny\pos{$\mathbf{+3.99}$}} & $\mathbf{48.90}$\,{\tiny\pos{$\mathbf{+0.87}$}} \\
        \bottomrule
    \end{tabular*}
\end{table}

The source model achieves $57.9$ mAP on its original 2019 domain, but its performance deteriorates on older tournaments, reaching only $37.64$ mAP in $1990$. 
In contrast, continuous SpoTTA progressively narrows this gap on several tournaments toward the end of the stream. 
It achieves $52.77$ mAP in $1994$ and $56.11$ mAP in $1990$, reducing their respective gaps to the source domain
reference from $17.32$ and $20.26$ points to just $5.13$ and $1.79$ points.

Episodic SpoTTA improves on Source in $8$ of the $15$ tournaments, but its performance still generally declines on older footage, reaching only $41.78$ in $1990$, which is far below the $57.9$ mAP achieved on the 2019 source domain and the $56.11$ mAP under the continuous setting.
Retaining adaptation state is therefore associated with substantially larger gains on several older tournaments than resetting at each tournament.

\subsection{Effect of Tether Cap}\label{sec:tether-cap}

In Table~\ref{tab:tether-cap}, we vary the tether-strength cap $m \in \{0,0.25,0.5,0.75,1\}$, which determines how strong the source statistics can contribute to the normalization statistics, while keeping all other settings fixed, with $m=0.5$ as the main configuration.
Setting $m=0$ disables the tether in both networks.

\begin{table}[ht]
    \centering
    \small
    \caption{\textbf{Effect of tether-strength cap under continuous adaptation.}
    Tight mAP is mean $\pm$ sample standard deviation over five seeds.
    Speed is the target stream's $1{,}604.3$ minutes of annotated playing time divided by mean processing time, including prediction and adaptation; $1\times$ denotes real-time video processing.
    Peak CUDA allocated memory is in GiB.}
    \label{tab:tether-cap}
    \setlength{\tabcolsep}{3pt}
    \begin{tabular}{@{}cccc@{}}
        \toprule
        \makecell{Tether\\cap $m$} & Tight mAP & \makecell{Speed relative\\to real time $\uparrow$} & \makecell{Peak memory\\(GiB)} \\
        \midrule
        $0$ & $44.11 \pm 0.98$ & $15.6\times$ & $72.94$ \\
        $0.25$ & $50.74 \pm 0.10$ & $14.0\times$ & $72.94$ \\
        $0.5$ (main) & $52.02 \pm 0.15$ & $11.8\times$ & $72.94$ \\
        $0.75$ & $52.53 \pm 0.18$ & $12.1\times$ & $72.94$ \\
        $1$ & $\boldsymbol{52.94 \pm 0.16}$ & $11.7\times$ & $72.94$ \\
        \bottomrule
    \end{tabular}
\end{table}

Removing the tether reduces tight mAP to $44.11$, below Source ($48.03$) and there is a clear incremental increase of tight mAP as we increase this cap.
A cap of $0.25$ raises accuracy to $50.74$, while $0.75$ and $1$ reach $52.53$ and $52.94$, respectively, exceeding the main setting ($52.02$) in results.
These results show that a stronger source contribution when needed, without being limited, can result in a higher score, with $m=1$ giving the highest accuracy among the tested settings.
Processing speed decreases from $15.6\times$ real time at $m=0$ to $11.7\times$ at $m=1$, showing that tethering the target statistics takes more time but is worth the wait for a higher accuracy ($+8.83$).

\subsection{Effect of Memory Size}\label{sec:appendix-memsize}

In Table~\ref{tab:memory-size}, we vary SpoTTA's memory size $b \in \{1,2,4,8\}$, which determines how many clips we could put in the memory, while keeping all other settings fixed, with $b=8$ as the main configuration.

\begin{table}[ht]
    \centering
    \small
    \caption{\textbf{Effect of memory size under continuous adaptation.}
    Tight mAP is mean $\pm$ sample standard deviation over five seeds.
    Speed is the target stream's $1{,}604.3$ minutes of annotated playing time divided by mean processing time, including prediction and adaptation; $1\times$ denotes real-time video processing.
    Peak CUDA allocated memory is in GiB.}
    \label{tab:memory-size}
    \setlength{\tabcolsep}{3pt}
    \begin{tabular}{@{}lccc@{}}
        \toprule
        \makecell{Memory\\size $b$} & Tight mAP & \makecell{Speed relative\\to real time $\uparrow$} & \makecell{Peak memory\\(GiB)} \\
        \midrule
        $1$ & $51.04 \pm 0.41$ & $20.9\times$ & $10.23$ \\
        $2$ & $51.57 \pm 0.15$ & $20.3\times$ & $18.74$ \\
        $4$ & $51.60 \pm 0.19$ & $18.3\times$ & $36.85$ \\
        $8$ (main) & $\boldsymbol{52.02 \pm 0.15}$ & $11.8\times$ & $72.94$ \\
        \bottomrule
    \end{tabular}
\end{table}

Increasing memory from one to eight clips gradually raises tight mAP from $51.04$ to $52.02$.
This gain though comes at a higher cost: peak memory increases from $10.23$ to $72.94$ GiB, and processing speed decreases from $20.9\times$ to $11.8\times$ real time.
Even one clip improves on Source ($51.04$ vs. $48.03$), showing that useful adaptation is possible with a small memory.





\subsection{Effect of Confidence Threshold}\label{sec:appendix-confidence-threshold}

We examine SpoTTA's sensitivity to the confidence threshold $\tau$, which determines whether a clip is eligible for memory insertion.
Table~\ref{tab:confidence-threshold} varies $\tau \in \{0.5,0.6,0.7,0.8,0.9\}$ while keeping all other settings fixed; $\tau=0.7$ is the main configuration.

\begin{table}[ht]
    \centering
    \small
    \caption{\textbf{Effect of confidence threshold under continuous adaptation.}
    Tight mAP is mean $\pm$ sample standard deviation over five seeds.
    Speed is the target stream's $1{,}604.3$ minutes of annotated playing time divided by mean processing time, including prediction and adaptation; $1\times$ denotes real-time video processing.
    Peak CUDA allocated memory is in GiB.}
    \label{tab:confidence-threshold}
    \setlength{\tabcolsep}{3pt}
    \begin{tabular}{@{}lccc@{}}
        \toprule
        \makecell{Confidence\\threshold $\tau$} & Tight mAP & \makecell{Speed relative\\to real time $\uparrow$} & \makecell{Peak memory\\(GiB)} \\
        \midrule
        $0.5$ & $\boldsymbol{52.61 \pm 0.10}$ & $9.1\times$ & $72.94$ \\
        $0.6$ & $52.38 \pm 0.30$ & $10.9\times$ & $72.94$ \\
        $0.7$ (main) & $52.02 \pm 0.15$ & $11.8\times$ & $72.94$ \\
        $0.8$ & $51.14 \pm 0.21$ & $15.5\times$ & $72.94$ \\
        $0.9$ & $49.48 \pm 0.13$ & $19.0\times$ & $72.94$ \\
        \bottomrule
    \end{tabular}
\end{table}

A threshold of $0.5$ gives the highest accuracy ($52.61$ mAP), exceeding the main setting of $0.7$ by $0.59$ points.
Increasing the threshold to $0.9$ reduces accuracy to $49.48$ but increases processing speed from $9.1\times$ to $19.0\times$ real time.
This is because a stricter gate allows fewer clips to trigger adaptation, which reduces computation time but results in a lower tight mAP, so we consider this trade-off and choose a confidence threshold of $0.7$ as our main setting.

\subsection{Effect of Tethering the Teacher, Student, or Both}\label{sec:appendix-teacher-student-tether}

We examine whether the source tether should be applied to the teacher, the student, or both networks.
Table~\ref{tab:teacher-student-tether} compares teacher-only and student-only tethering against the main configuration, which tethers both.

\begin{table}[ht]
    \centering
    \small
    \caption{\textbf{Effect of tethering the teacher, student, or both under continuous adaptation.}
    Tight mAP is mean $\pm$ sample standard deviation over five seeds.
    Speed is the target stream's $1{,}604.3$ minutes of annotated playing time divided by mean processing time, including prediction and adaptation; $1\times$ denotes real-time video processing.
    Peak CUDA allocated memory is in GiB.}
    \label{tab:teacher-student-tether}
    \setlength{\tabcolsep}{3pt}
    \begin{tabular}{@{}lccc@{}}
        \toprule
        \makecell{Tethered\\networks} & Tight mAP & \makecell{Speed relative\\to real time $\uparrow$} & \makecell{Peak memory\\(GiB)} \\
        \midrule
        Teacher only & $23.04 \pm 1.10$ & $8.5\times$ & $72.94$ \\
        Student only & $48.91 \pm 0.22$ & $13.7\times$ & $72.94$ \\
        Both (main) & $\boldsymbol{52.02 \pm 0.15}$ & $11.8\times$ & $72.94$ \\
        \bottomrule
    \end{tabular}
\end{table}

Tethering both networks gives the highest accuracy ($52.02$ mAP), compared with student-only ($48.91$) and teacher-only tethering ($23.04$).
The large drop with teacher-only tethering shows the importance of also constraining the student over a long stream.
Tethering both improves on student-only tethering by $3.11$ mAP, supporting the use of the tether in both networks during continuous adaptation.

\section{Qualitative Results}

\begin{figure*}[t]
    \centering
    \begin{subfigure}[t]{0.48\linewidth}
        \centering
        \parbox[c][0.21\textheight][c]{\linewidth}{\centering
            \includegraphics[width=\linewidth,height=0.21\textheight,keepaspectratio,trim={5bp 1bp 4bp 13bp},clip]{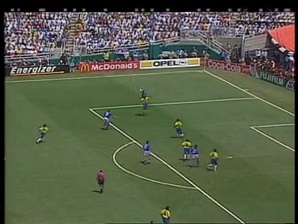}}\\[3pt]
        \includegraphics[width=\linewidth]{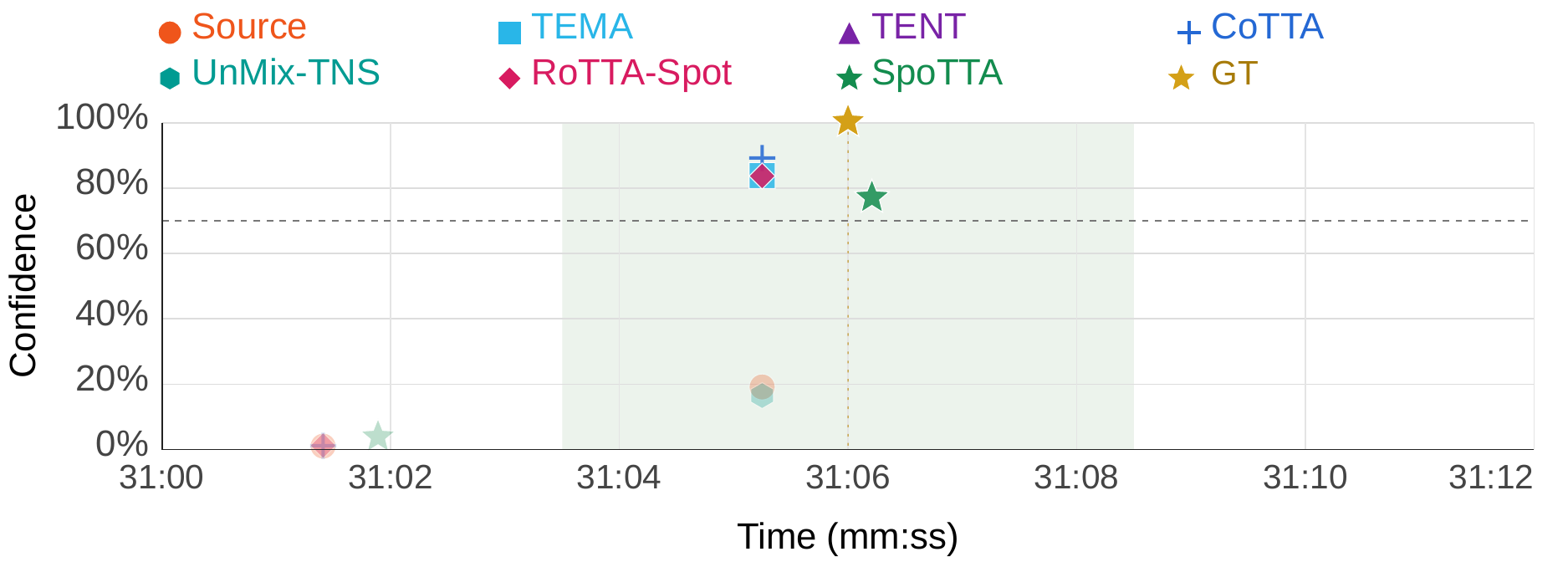}
        \caption{FWC1994, second half, header 37 at 31:06.}
        \label{fig:qual-temporal-1}
    \end{subfigure}\hfill
    \begin{subfigure}[t]{0.48\linewidth}
        \centering
        \parbox[c][0.21\textheight][c]{\linewidth}{\centering
            \includegraphics[width=\linewidth,height=0.21\textheight,keepaspectratio,trim={5bp 1bp 4bp 13bp},clip]{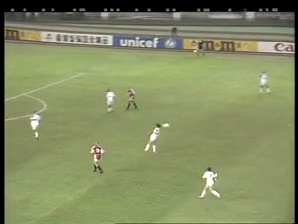}}\\[3pt]
        \includegraphics[width=\linewidth]{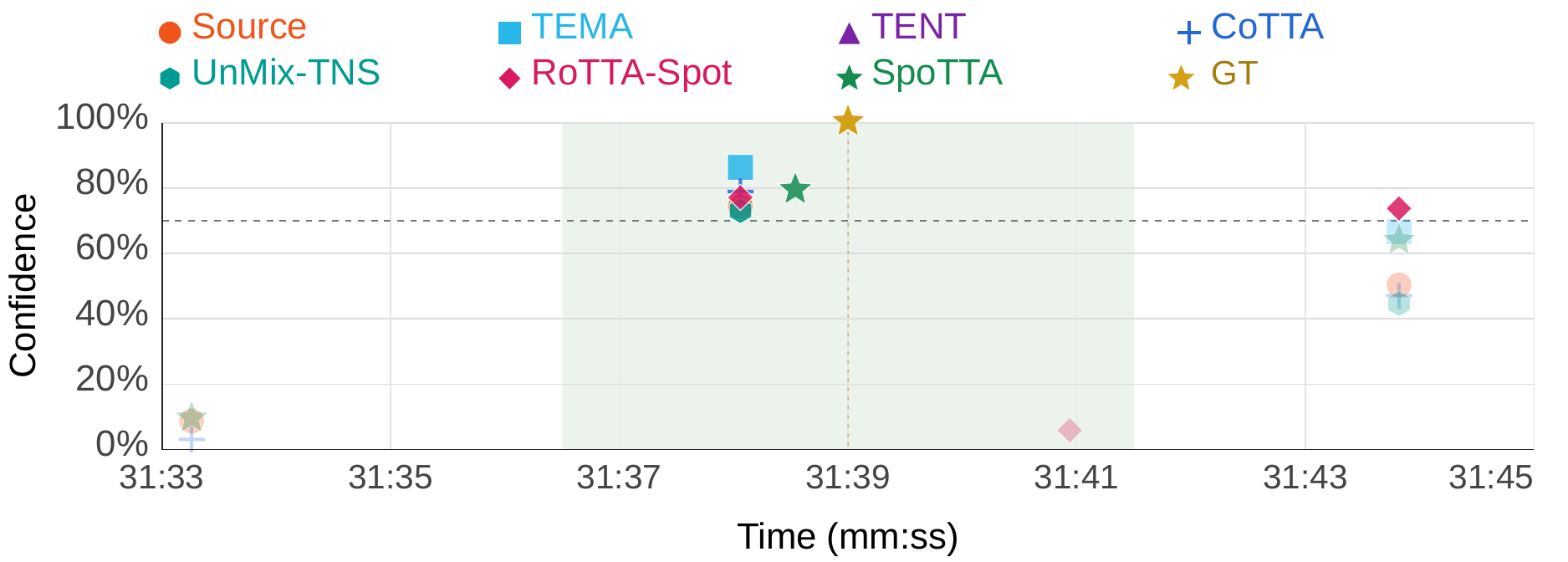}
        \caption{FWWC1991, first half, header 64 at 31:39.}
        \label{fig:qual-temporal-2}
    \end{subfigure}
    \caption{\textbf{\faClock~Temporal footage degradation.} In these older broadcasts, SpoTTA places detections closer to the annotated ground truth headers than the other methods. Both examples show older $4{:}3$ broadcasts with visible differences in image quality and color appearance from the source footage.}
    \label{fig:qual-temporal}
\end{figure*}

\begin{figure*}[t]
    \centering
    \begin{subfigure}[t]{0.48\linewidth}
        \centering
        \parbox[c][0.21\textheight][c]{\linewidth}{\centering
            \includegraphics[width=\linewidth,height=0.21\textheight,keepaspectratio]{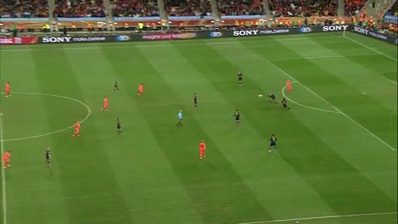}}\\[3pt]
        \includegraphics[width=\linewidth]{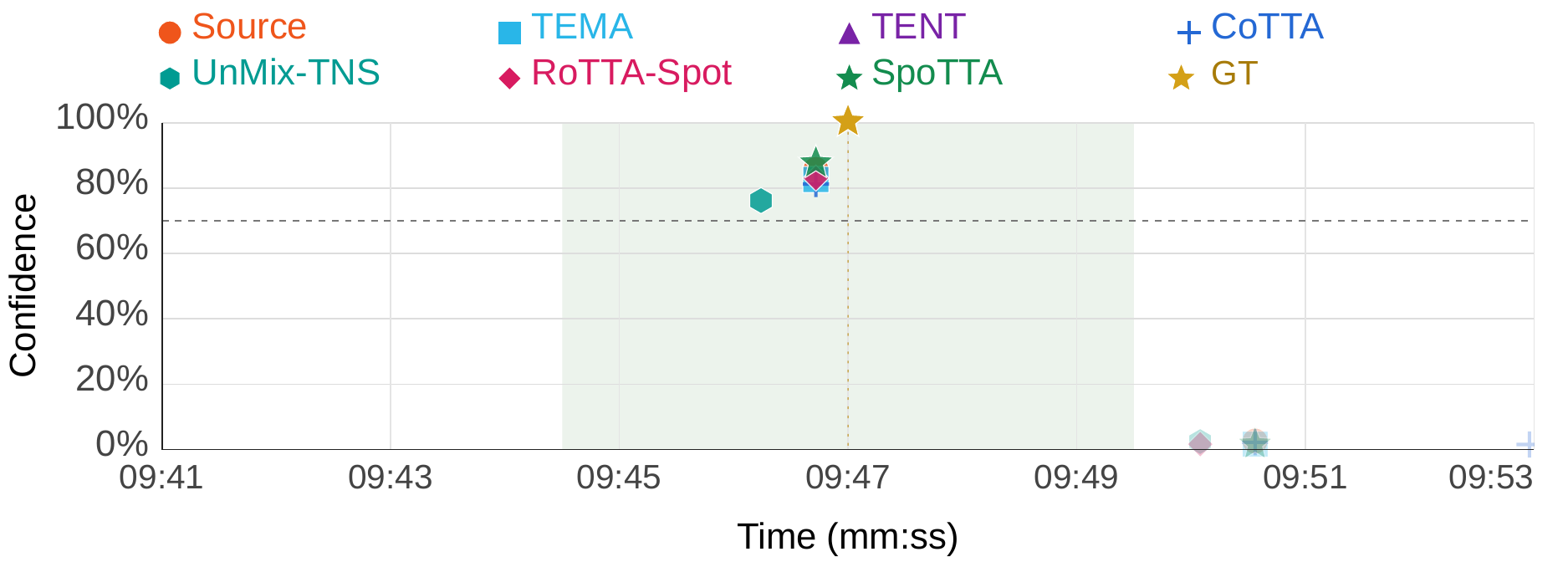}
        \caption{FWC2010, second half of extra time, header 9 at 09:47.}
        \label{fig:qual-gender-1}
    \end{subfigure}\hfill
    \begin{subfigure}[t]{0.48\linewidth}
        \centering
        \parbox[c][0.21\textheight][c]{\linewidth}{\centering
            \includegraphics[width=\linewidth,height=0.21\textheight,keepaspectratio,trim={5bp 1bp 4bp 13bp},clip]{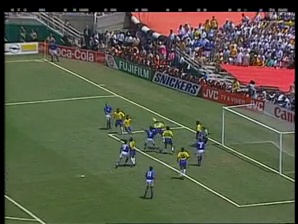}}\\[3pt]
        \includegraphics[width=\linewidth]{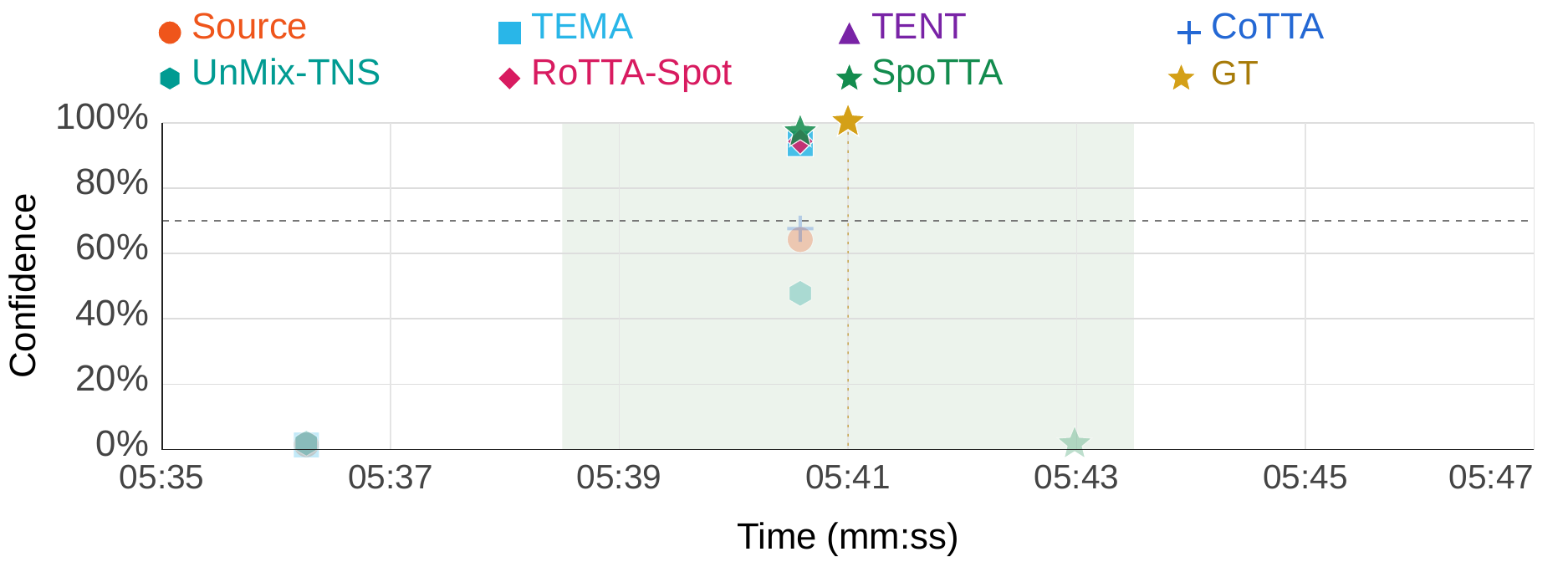}
        \caption{FWC1994, second half, header 9 at 05:41.}
        \label{fig:qual-gender-2}
    \end{subfigure}
    \caption{\textbf{\faMars~Gender shift.} These examples are drawn from men's tournaments, whereas the source model is trained on women's football footage. Several methods predict the header at the same timestamp, but SpoTTA assigns the highest confidence in both examples.}
    \label{fig:qual-gender}
\end{figure*}

\begin{figure*}[t]
    \centering
    \begin{subfigure}[t]{0.48\linewidth}
        \centering
        \parbox[c][0.21\textheight][c]{\linewidth}{\centering
            \includegraphics[width=\linewidth,height=0.21\textheight,keepaspectratio,trim={5bp 1bp 4bp 13bp},clip]{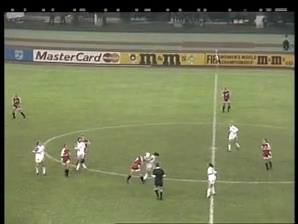}}\\[3pt]
        \includegraphics[width=\linewidth]{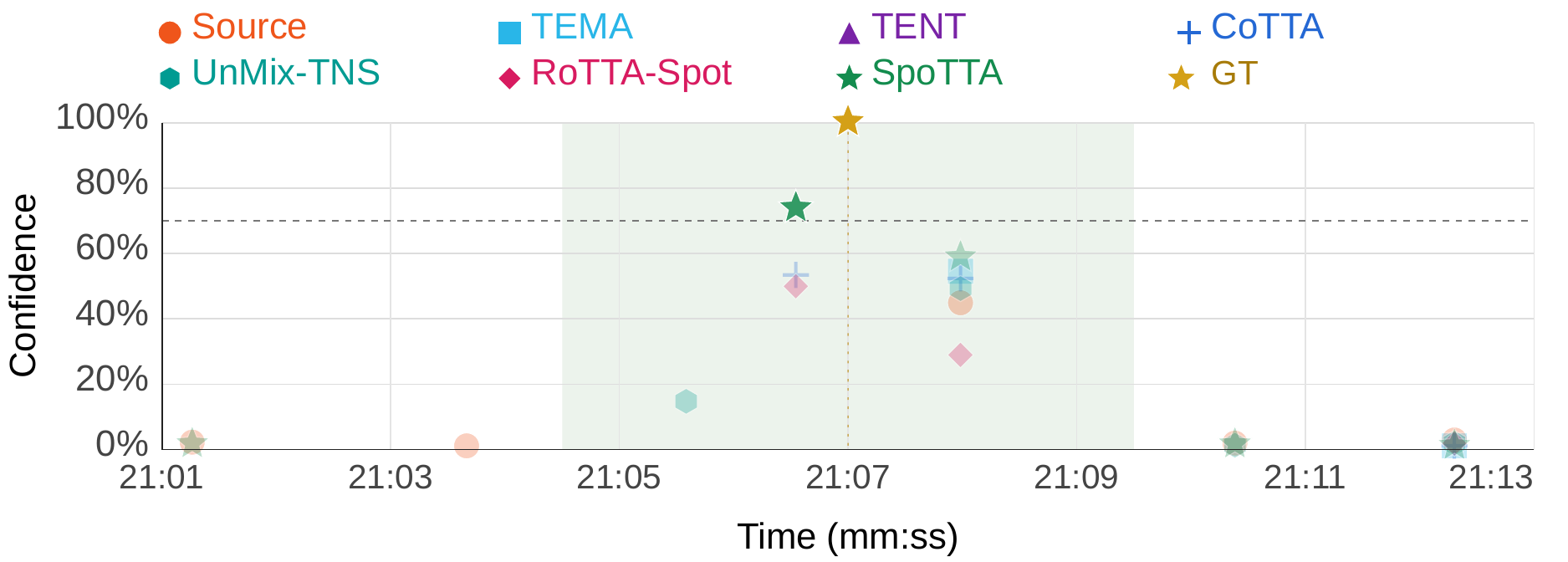}
        \caption{FWWC1991, second half, header 40 at 21:07.}
        \label{fig:qual-lighting-1}
    \end{subfigure}\hfill
    \begin{subfigure}[t]{0.48\linewidth}
        \centering
        \parbox[c][0.21\textheight][c]{\linewidth}{\centering
            \includegraphics[width=\linewidth,height=0.21\textheight,keepaspectratio]{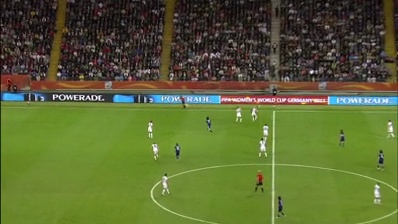}}\\[3pt]
        \includegraphics[width=\linewidth]{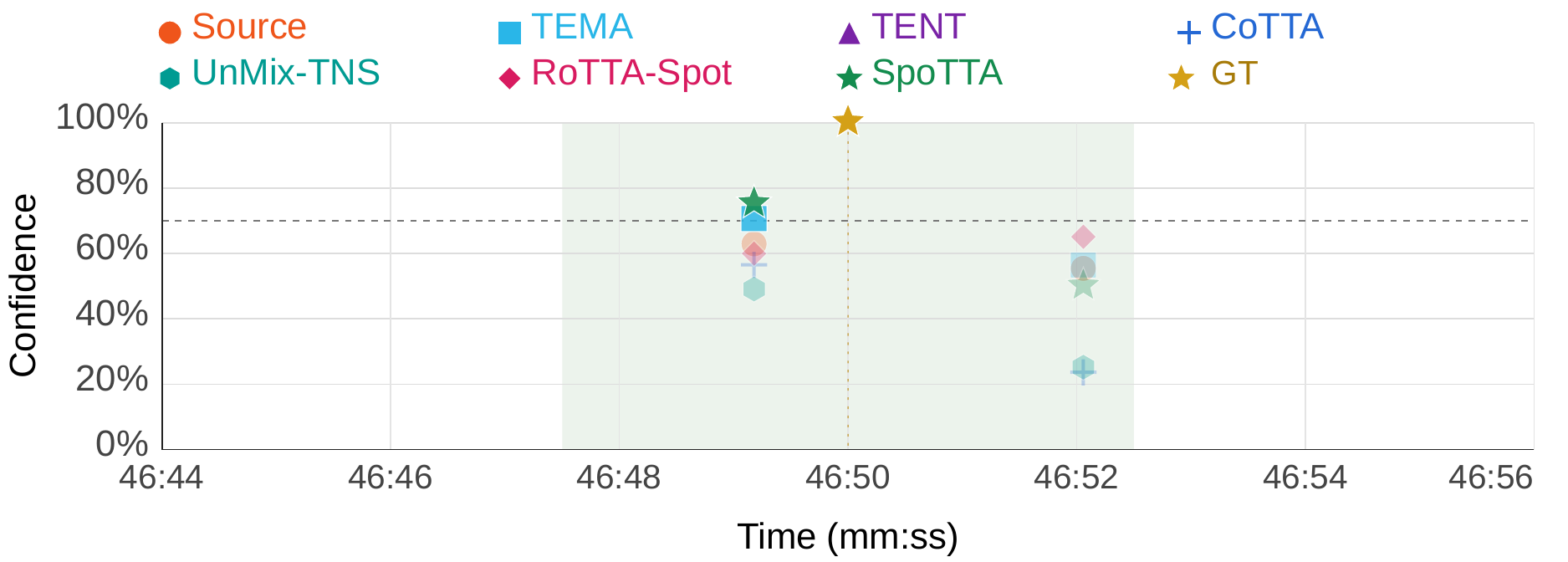}
        \caption{FWWC2011, second half, header 53 at 46:50.}
        \label{fig:qual-lighting-2}
    \end{subfigure}
    \caption{\textbf{\faMoon~Broadcast lighting.} Both examples show matches played under stadium floodlights. Left: only SpoTTA exceeds the threshold near the annotated header. Right: SpoTTA assigns the highest confidence among the seven methods.}
    \label{fig:qual-lighting}
\end{figure*}

\begin{figure*}[t]
    \centering
    \begin{subfigure}[t]{0.48\linewidth}
        \centering
        \parbox[c][0.21\textheight][c]{\linewidth}{\centering
            \includegraphics[width=\linewidth,height=0.21\textheight,keepaspectratio,trim={3bp 1bp 5bp 13bp},clip]{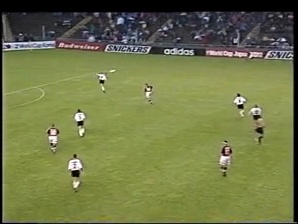}}\\[3pt]
        \includegraphics[width=\linewidth]{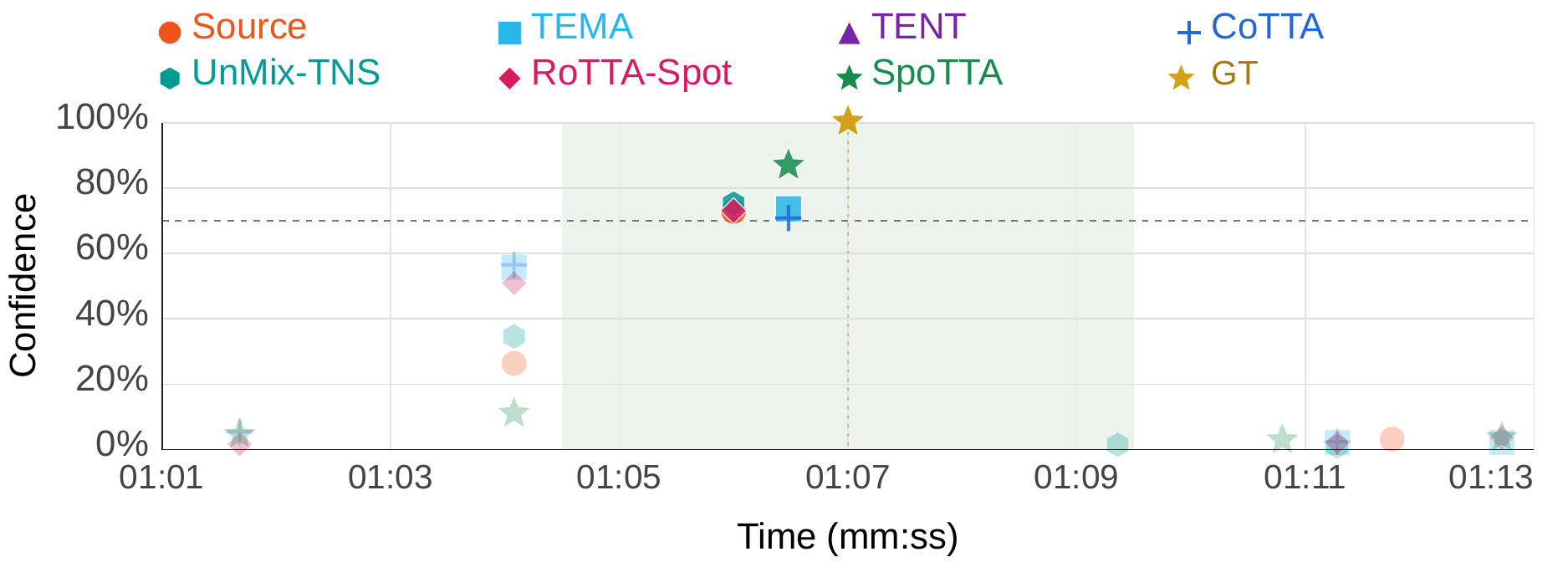}
        \caption{FWWC1995, second half, header 2 at 01:07.}
        \label{fig:qual-shading-1}
    \end{subfigure}\hfill
    \begin{subfigure}[t]{0.48\linewidth}
        \centering
        \parbox[c][0.21\textheight][c]{\linewidth}{\centering
            \includegraphics[width=\linewidth,height=0.21\textheight,keepaspectratio]{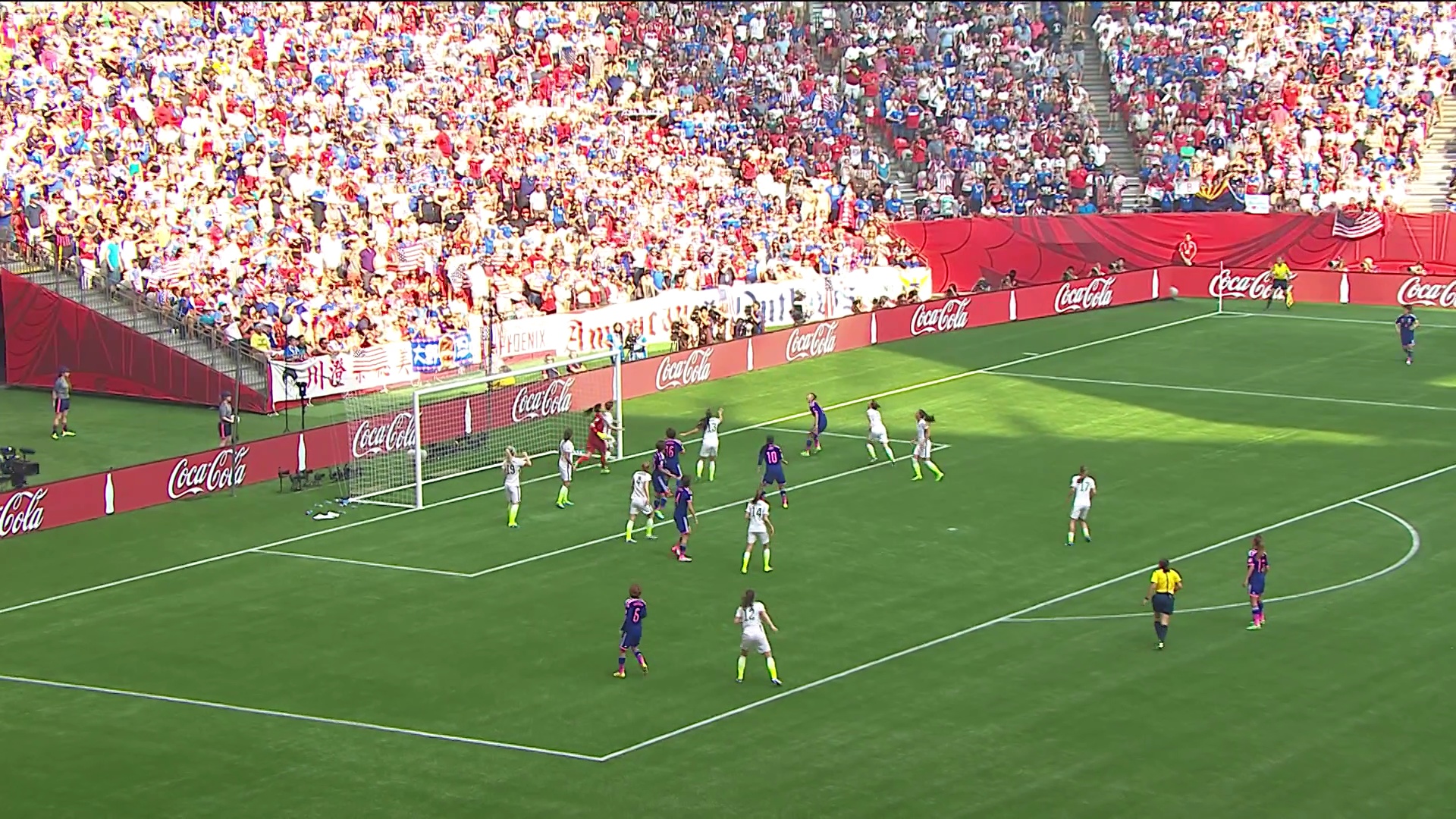}}\\[3pt]
        \includegraphics[width=\linewidth]{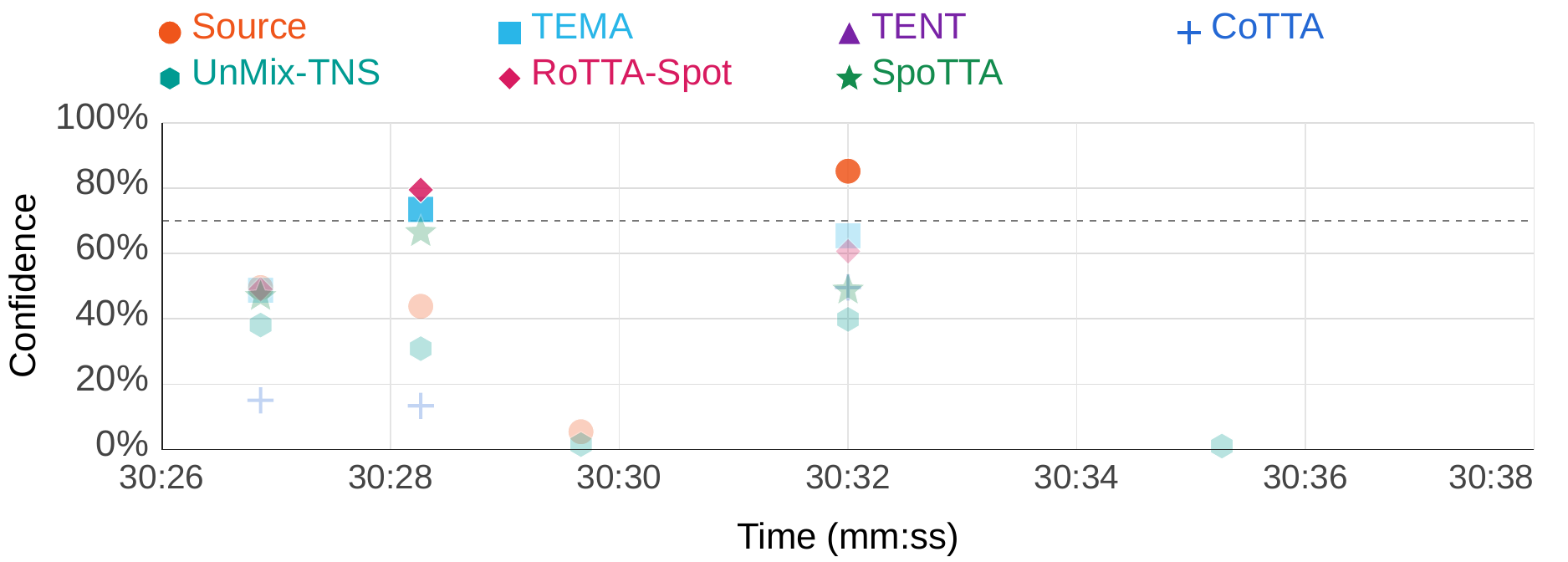}
        \caption{FWWC2015, second half, 30:32 (no annotated header).}
        \label{fig:qual-shading-2}
    \end{subfigure}
    \caption{\textbf{\faSun~Environmental shading and weather.} Left: rainy footage from 1995, where SpoTTA assigns the highest confidence. Right: sunny patches and stadium shadows in 2015, where Source, TEMA, and RoTTA-Spot produce false-positive header detections while SpoTTA suppresses itself and produces no detection above the threshold.}
    \label{fig:qual-shading}
\end{figure*}

\begin{figure*}[t]
    \centering
    \begin{subfigure}[t]{0.48\linewidth}
        \centering
        \parbox[c][0.21\textheight][c]{\linewidth}{\centering
            \includegraphics[width=\linewidth,height=0.21\textheight,keepaspectratio,trim={3bp 0bp 3bp 0bp},clip]{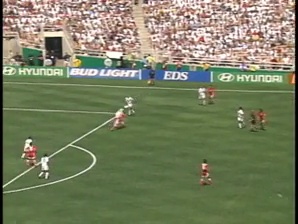}}\\[3pt]
        \includegraphics[width=\linewidth]{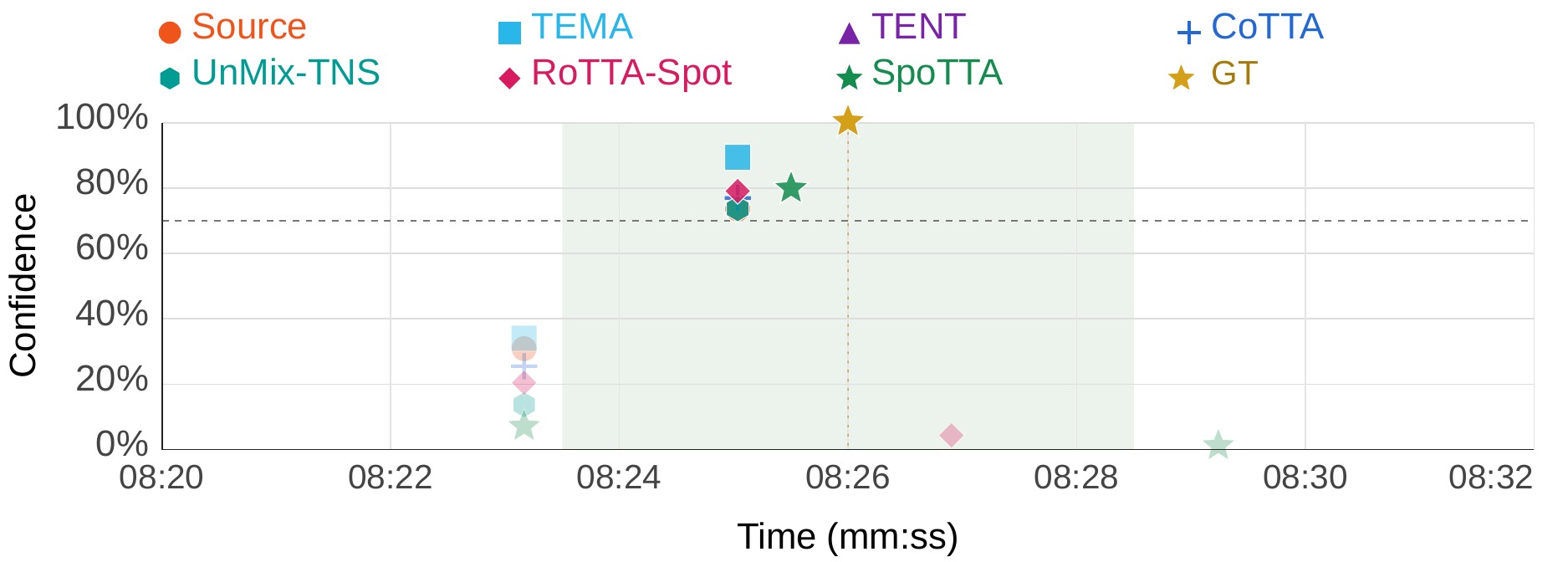}
        \caption{FWWC1999, second half of extra time, header 4 at 08:26.}
        \label{fig:qual-viewpoint-1}
    \end{subfigure}\hfill
    \begin{subfigure}[t]{0.48\linewidth}
        \centering
        \parbox[c][0.21\textheight][c]{\linewidth}{\centering
            \includegraphics[width=\linewidth,height=0.21\textheight,keepaspectratio]{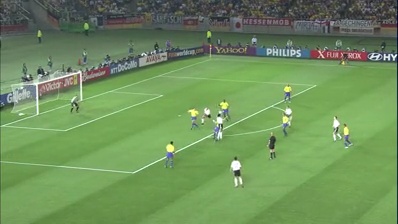}}\\[3pt]
        \includegraphics[width=\linewidth]{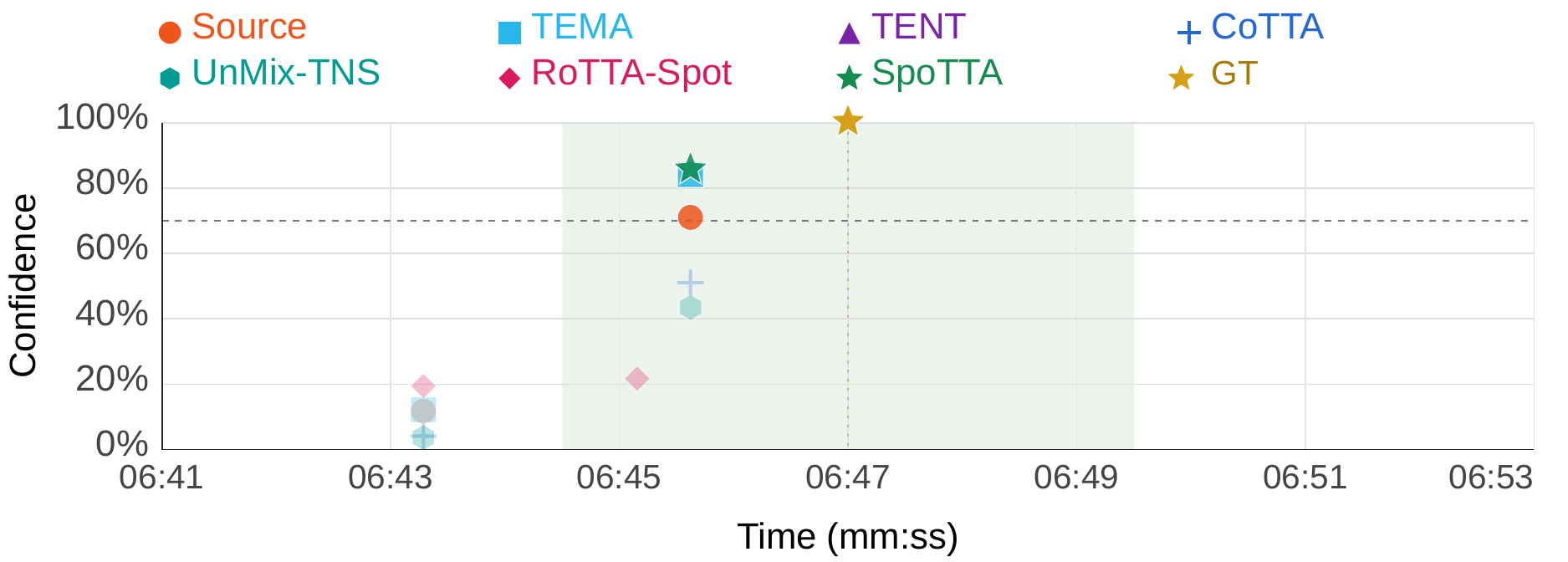}
        \caption{FWC2002, first half, header 13 at 06:47.}
        \label{fig:qual-viewpoint-2}
    \end{subfigure}
    \caption{\textbf{\faSearch~Camera distance and elevation.} 
    These examples show viewpoints that are different from the distant and elevated source viewpoint.
    Left: SpoTTA localizes the header more precisely than the other methods. Right: SpoTTA assigns highest confidence among the methods.}
    \label{fig:qual-viewpoint}
\end{figure*}

\begin{figure*}[t]
    \centering
    \begin{subfigure}[t]{0.48\linewidth}
        \centering
        \parbox[c][0.21\textheight][c]{\linewidth}{\centering
            \includegraphics[width=\linewidth,height=0.21\textheight,keepaspectratio,trim={5bp 1bp 4bp 13bp},clip]{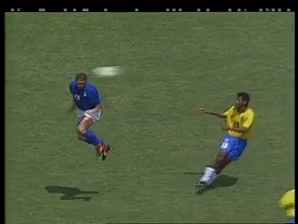}}\\[3pt]
        \includegraphics[width=\linewidth]{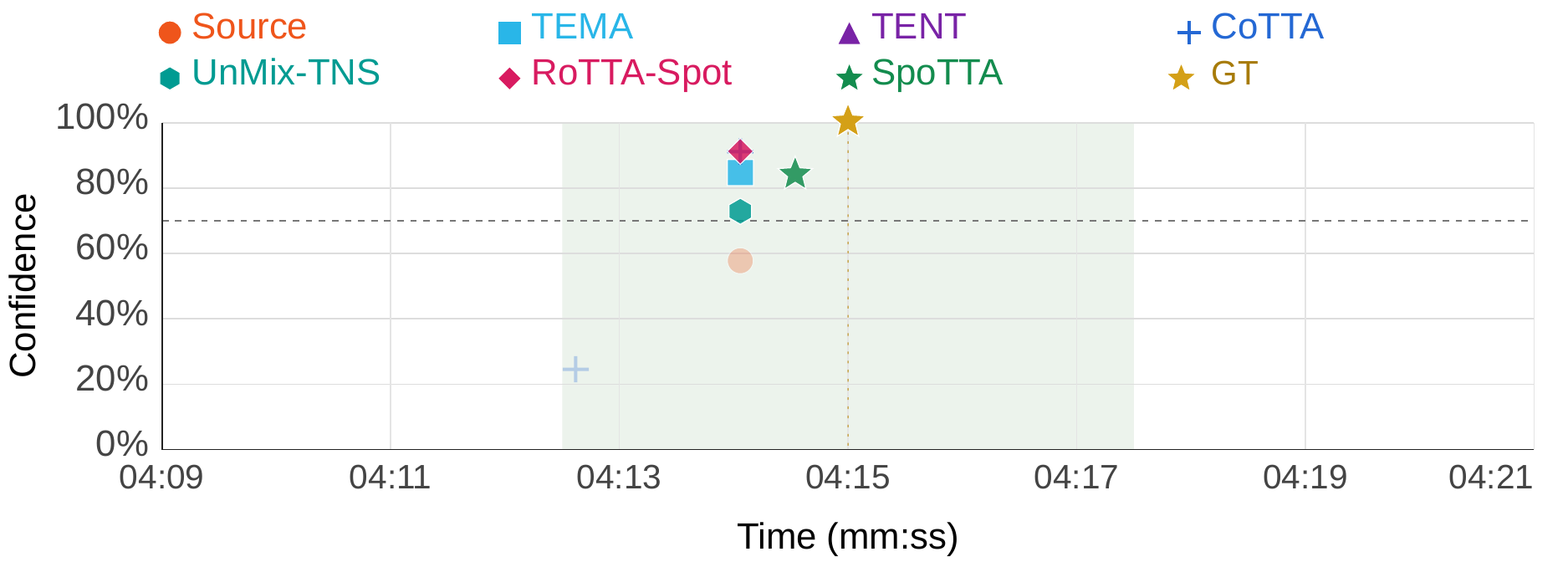}
        \caption{FWC1994, second half of extra time, header 3 at 04:15.}
        \label{fig:qual-alternate-1}
    \end{subfigure}\hfill
    \begin{subfigure}[t]{0.48\linewidth}
        \centering
        \parbox[c][0.21\textheight][c]{\linewidth}{\centering
            \includegraphics[width=\linewidth,height=0.21\textheight,keepaspectratio]{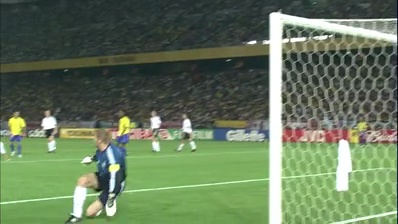}}\\[3pt]
        \includegraphics[width=\linewidth]{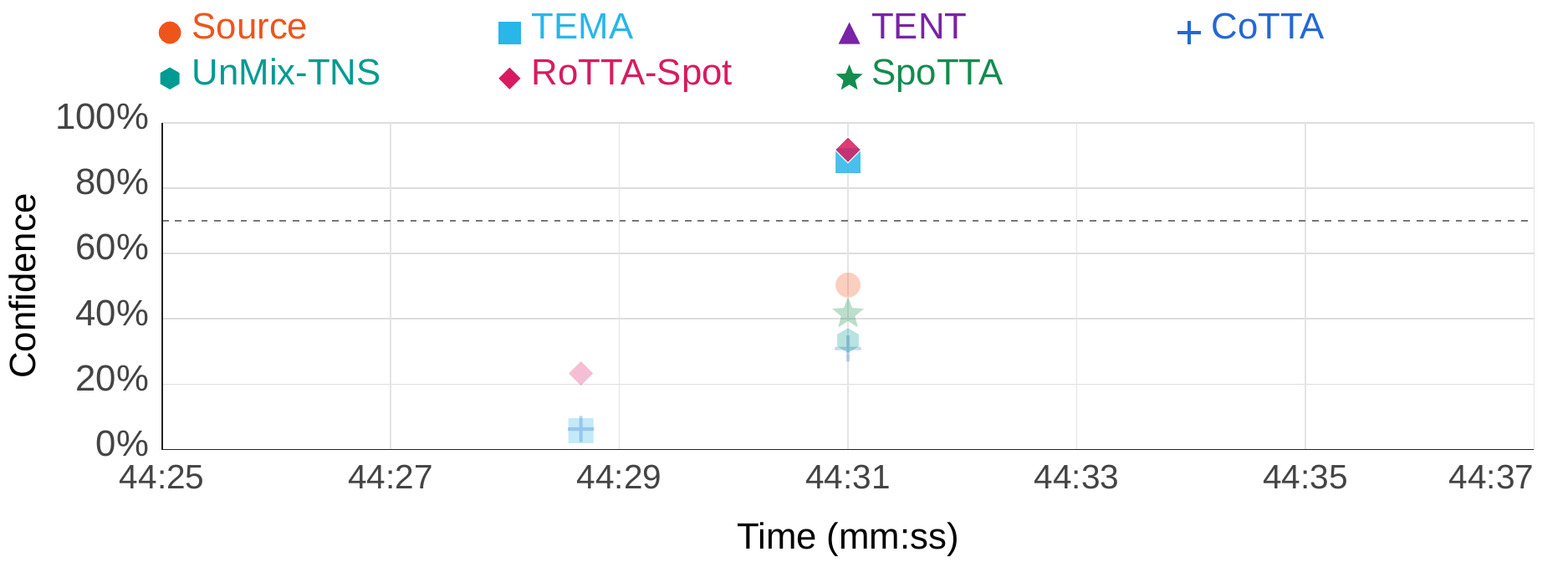}
        \caption{FWC2002, first half, goalkeeper save at 44:31 (no header).}
        \label{fig:qual-alternate-2}
    \end{subfigure}
    \caption{\textbf{\faVideo~Alternate broadcast framing.} Left: a close-up header, which SpoTTA localizes more closely than the other methods. Right: a goalkeeper save shown from behind the goal, with no annotated header in the window. TEMA and RoTTA-Spot produce false positive detections, while SpoTTA remains below the threshold.}
    \label{fig:qual-alternate}
\end{figure*}

\begin{figure*}[t]
    \centering
    \begin{subfigure}[t]{0.48\linewidth}
        \centering
        \parbox[c][0.21\textheight][c]{\linewidth}{\centering
            \includegraphics[width=\linewidth,height=0.21\textheight,keepaspectratio,trim={5bp 1bp 7bp 13bp},clip]{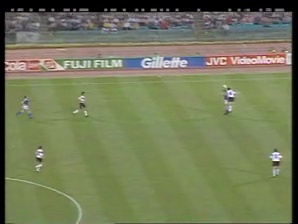}}\\[3pt]
        \includegraphics[width=\linewidth]{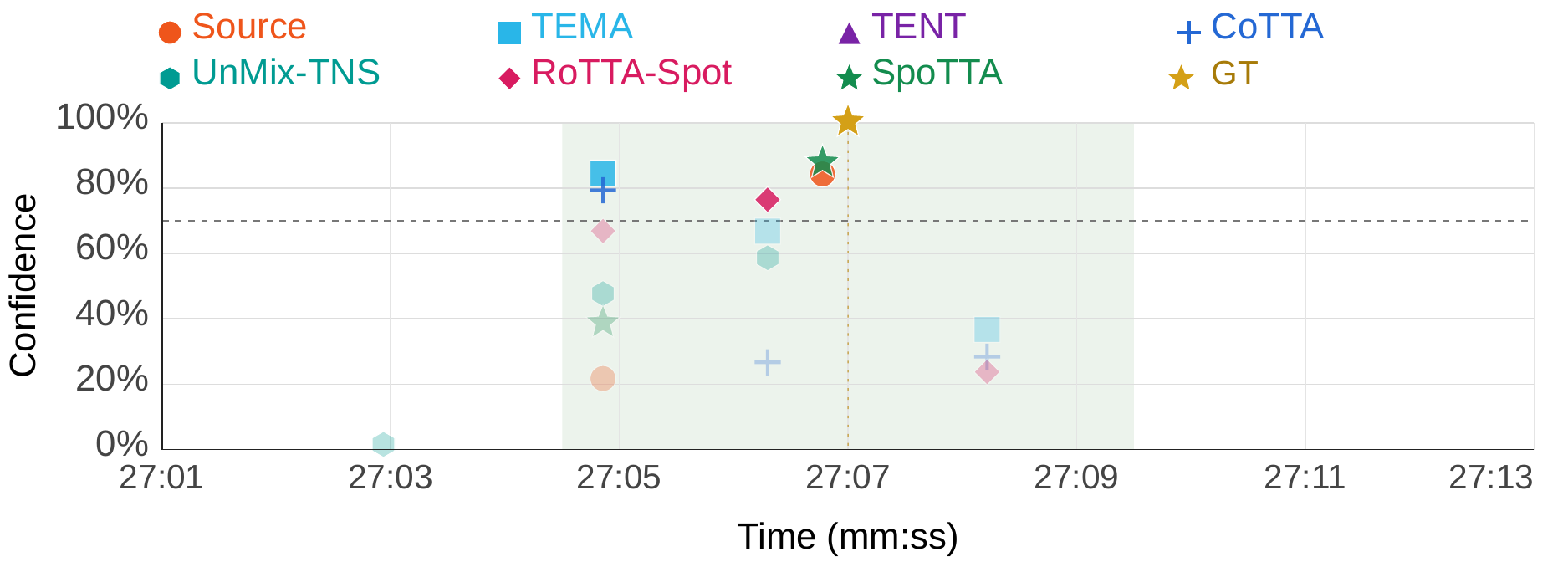}
        \caption{FWC1990, second half, header 19 at 27:07.}
        \label{fig:qual-heavy1990-1}
    \end{subfigure}\hfill
    \begin{subfigure}[t]{0.48\linewidth}
        \centering
        \parbox[c][0.21\textheight][c]{\linewidth}{\centering
            \includegraphics[width=\linewidth,height=0.21\textheight,keepaspectratio,trim={5bp 1bp 7bp 13bp},clip]{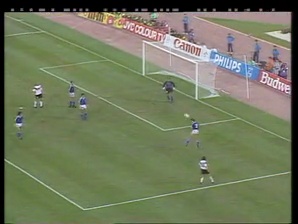}}\\[3pt]
        \includegraphics[width=\linewidth]{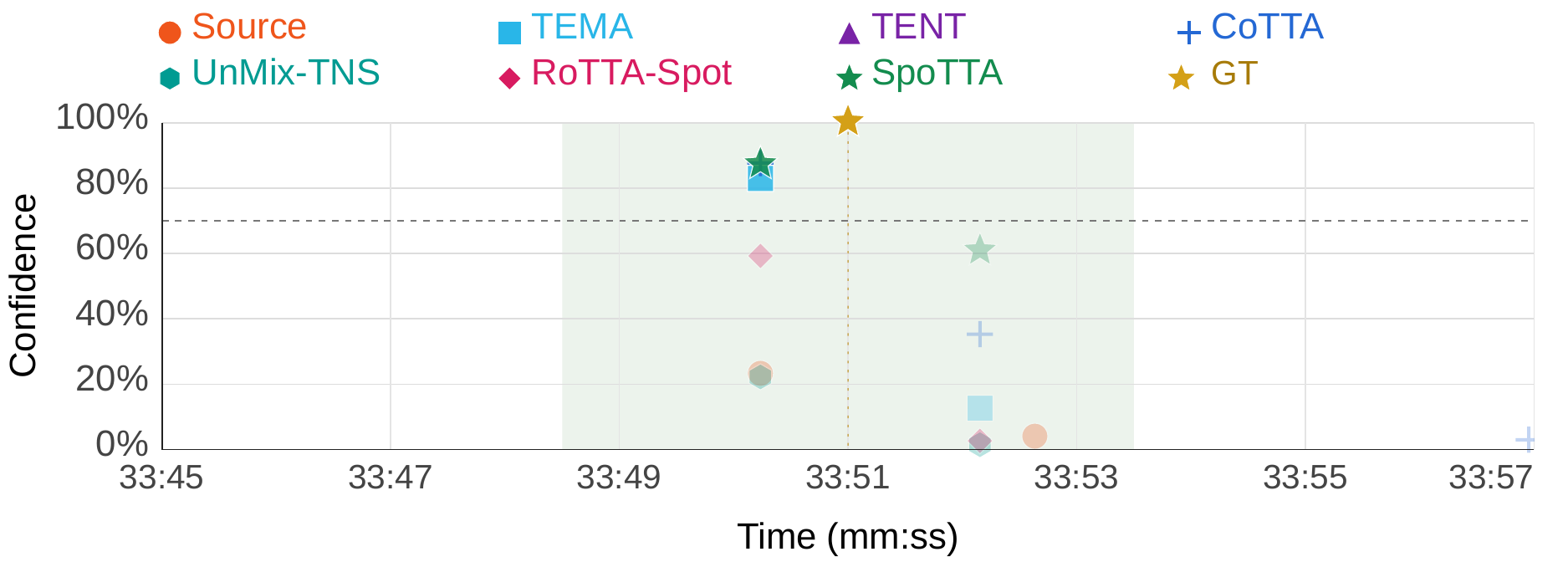}
        \caption{FWC1990, first half, header 28 at 33:51.}
        \label{fig:qual-heavy1990-2}
    \end{subfigure}
    \caption{\textbf{Combined heavy shifts in 1990.} This final has the highest aggregate shift score (4.61) among the target tournaments, with as many as five shifts (\faMars, \faMoon, \faVideo, \faSearch, \faClock). Left: SpoTTA assigns the highest confidence. Right: SpoTTA detects a header missed by Source and RoTTA-Spot at the threshold.}
    \label{fig:qual-heavy1990}
\end{figure*}

We compare SpoTTA with Source, TENT, TEMA, CoTTA, UnMix-TNS,
and RoTTA-Spot under the visual shifts described in Section~\ref{supp:visual-shifts}.
Figures~\ref{fig:qual-temporal}, \ref{fig:qual-gender},
\ref{fig:qual-lighting}, \ref{fig:qual-shading},
\ref{fig:qual-viewpoint}, and \ref{fig:qual-alternate} illustrate
footage degradation, gender, lighting, shading and weather,
camera distance and elevation, and alternate broadcasts,
respectively. 
Figure~\ref{fig:qual-heavy1990} shows more examples of how the adapters perform on the most heavily-shifted final: 1990. 
Each video frame appears above its corresponding detection graph, showing all seven methods under
continuous adaptation and a confidence display threshold of $0.7$. 
Gold stars mark ground-truth times, green stars represent
SpoTTA, and shaded bands indicate $\pm2.5$ seconds around each
annotation. 
Faint markers fall below the confidence threshold and are not treated as detections.
The suppression examples contain no annotated header within the displayed window.

%% file: main.bbl
\begin{thebibliography}{10}
\providecommand{\natexlab}[1]{#1}
\providecommand{\url}[1]{\texttt{#1}}
\expandafter\ifx\csname urlstyle\endcsname\relax
  \providecommand{\doi}[1]{doi: #1}\else
  \providecommand{\doi}{doi: \begingroup \urlstyle{rm}\Url}\fi

\bibitem[Alhuwaider et~al.(2025)Alhuwaider, Alfarra, Perez, Ramazanova, and Ghanem]{alhuwaider2025advmem}
Shyma Alhuwaider, Motasem Alfarra, Juan~C Perez, Merey Ramazanova, and Bernard Ghanem.
\newblock Advmem: Adversarial memory initialization for realistic test-time adaptation via tracklet-based benchmarking.
\newblock \emph{arXiv preprint arXiv:2509.02182}, 2025.

\bibitem[Geiger et~al.(2012)Geiger, Lenz, and Urtasun]{geiger2012we}
Andreas Geiger, Philip Lenz, and Raquel Urtasun.
\newblock Are we ready for autonomous driving? the kitti vision benchmark suite.
\newblock In \emph{Proceedings of the IEEE Conference on Computer Vision and Pattern Recognition (CVPR)}, 2012.

\bibitem[Giancola et~al.(2023)Giancola, Cioppa, Georgieva, Billingham, Serner, Peek, Ghanem, and Van~Droogenbroeck]{giancola2023towards}
Silvio Giancola, Anthony Cioppa, Julia Georgieva, Johsan Billingham, Andreas Serner, Kerry Peek, Bernard Ghanem, and Marc Van~Droogenbroeck.
\newblock Towards active learning for action spotting in association football videos.
\newblock In \emph{2023 IEEE/CVF Conference on Computer Vision and Pattern Recognition Workshops (CVPRW)}, pages 5098--5108. IEEE, 2023.

\bibitem[Klinghoffer et~al.(2023)Klinghoffer, Philion, Chen, Litany, Gojcic, Joo, Raskar, Fidler, and Alvarez]{klinghoffer2023towards}
Tzofi Klinghoffer, Jonah Philion, Wenzheng Chen, Or Litany, Zan Gojcic, Jungseock Joo, Ramesh Raskar, Sanja Fidler, and Jose~M Alvarez.
\newblock Towards viewpoint robustness in bird's eye view segmentation.
\newblock In \emph{Proceedings of the IEEE/CVF International Conference on Computer Vision}, pages 8515--8524, 2023.

\bibitem[Lin et~al.(2023)Lin, Gao, Zhang, Pollefeys, Van~Gool, and Yu]{lin2023vitta}
Wei Lin, Shijie Gao, Jiaming Zhang, Marc Pollefeys, Luc Van~Gool, and Fisher Yu.
\newblock Video test-time adaptation for action recognition.
\newblock In \emph{Proceedings of the IEEE/CVF Conference on Computer Vision and Pattern Recognition (CVPR)}, 2023.

\bibitem[Logacjov et~al.(2021)Logacjov, Bach, Kongsvold, B{\aa}rdstu, and Mork]{harth_779}
Aleksej Logacjov, Kerstin Bach, Atle Kongsvold, Hilde~Bremseth B{\aa}rdstu, and Paul~Jarle Mork.
\newblock Harth: a human activity recognition dataset for machine learning.
\newblock \emph{Sensors}, 21\penalty0 (23):\penalty0 7853, 2021.

\bibitem[Netzer et~al.(2011)Netzer, Wang, Coates, Bissacco, Wu, and Ng]{netzer2011reading}
Yuval Netzer, Tao Wang, Adam Coates, Alessandro Bissacco, Bo Wu, and Andrew~Y Ng.
\newblock Reading digits in natural images with unsupervised feature learning.
\newblock In \emph{NeurIPS Workshop on Deep Learning and Unsupervised Feature Learning}, 2011.

\bibitem[Peng et~al.(2017)Peng, Usman, Kaushik, Hoffman, Wang, and Saenko]{peng2017visda}
Xingchao Peng, Ben Usman, Neela Kaushik, Judy Hoffman, Dequan Wang, and Kate Saenko.
\newblock Visda: The visual domain adaptation challenge.
\newblock \emph{arXiv preprint arXiv:1710.06924}, 2017.

\bibitem[Pu et~al.(2023)Pu, Chhatkuli, Paudel, and Van~Gool]{pu2023rdumb}
Thomas Pu, Ajad Chhatkuli, Danda~Pani Paudel, and Luc Van~Gool.
\newblock Rdumb: A simple approach that questions our progress in continual test-time adaptation.
\newblock In \emph{Advances in Neural Information Processing Systems (NeurIPS)}, 2023.

\bibitem[Venkateswara et~al.(2017)Venkateswara, Eusebio, Orbes-Arango, and Panchanathan]{venkateswara2017deep}
Hemanth Venkateswara, Jose Eusebio, Saurav Orbes-Arango, and Sethuraman Panchanathan.
\newblock Deep hashing network for unsupervised domain adaptation.
\newblock In \emph{Proceedings of the IEEE Conference on Computer Vision and Pattern Recognition (CVPR)}, 2017.

\end{thebibliography}


\begin{thebibliography}{49}
\providecommand{\natexlab}[1]{#1}
\providecommand{\url}[1]{\texttt{#1}}
\expandafter\ifx\csname urlstyle\endcsname\relax
  \providecommand{\doi}[1]{doi: #1}\else
  \providecommand{\doi}{doi: \begingroup \urlstyle{rm}\Url}\fi

\bibitem[Alhuwaider et~al.(2026)Alhuwaider, Alsaedy, Ramazanova, Giancola, and Ghanem]{alhuwaider2026gotta}
Shyma Alhuwaider, Yasmeen Alsaedy, Merey Ramazanova, Silvio Giancola, and Bernard Ghanem.
\newblock Gotta be diverse: Rethinking memory policies for test-time adaptation.
\newblock \emph{arXiv preprint arXiv:2605.19890}, 2026.

\bibitem[Cabado et~al.(2024)Cabado, Cioppa, Giancola, Villa, Guijarro-Berdi{\~n}as, Padr{\'o}n, Ghanem, and Van~Droogenbroeck]{cabado2024beyond}
Bruno Cabado, Anthony Cioppa, Silvio Giancola, Andr{\'e}s Villa, Bertha Guijarro-Berdi{\~n}as, Emilio~J Padr{\'o}n, Bernard Ghanem, and Marc Van~Droogenbroeck.
\newblock Beyond the premier: Assessing action spotting transfer capability across diverse domains.
\newblock In \emph{Proceedings of the IEEE/CVF Conference on Computer Vision and Pattern Recognition}, pages 3386--3398, 2024.

\bibitem[Cha et~al.(2025)Cha, Kim, Chung, Gong, and Lee]{cha2025snaplowlatencytesttimeadaptation}
Hyeongheon Cha, Dong~Min Kim, Hye~Won Chung, Taesik Gong, and Sung-Ju Lee.
\newblock Snap: Low-latency test-time adaptation with sparse updates, 2025.

\bibitem[Cioppa et~al.(2020)Cioppa, Deli\`ege, Giancola, Ghanem, Van~Droogenbroeck, Gade, and Moeslund]{Cioppa2020AContextaware}
Anthony Cioppa, Adrien Deli\`ege, Silvio Giancola, Bernard Ghanem, Marc Van~Droogenbroeck, Rikke Gade, and Thomas~B. Moeslund.
\newblock A context-aware loss function for action spotting in soccer videos.
\newblock pages 13123--13133, 2020.

\bibitem[Deliège et~al.(2021)Deliège, Cioppa, Giancola, Seikavandi, Dueholm, Nasrollahi, Ghanem, Moeslund, and Van~Droogenbroeck]{deliege2021soccernetv2}
Adrien Deliège, Anthony Cioppa, Silvio Giancola, Meisam~J. Seikavandi, Jacob~V. Dueholm, Kamal Nasrollahi, Bernard Ghanem, Thomas~B. Moeslund, and Marc Van~Droogenbroeck.
\newblock Soccernet-v2: A dataset and benchmarks for holistic understanding of broadcast soccer videos.
\newblock In \emph{Proceedings of the IEEE/CVF Conference on Computer Vision and Pattern Recognition (CVPR) Workshops}, pages 4508--4519, 2021.

\bibitem[G{\'e}rin et~al.(2024)G{\'e}rin, Halin, Cioppa, Henry, Ghanem, Macq, De~Vleeschouwer, and Van~Droogenbroeck]{Gerin2024MultiStream}
Beno{\^i}t G{\'e}rin, Ana{\"i}s Halin, Anthony Cioppa, Maxim Henry, Bernard Ghanem, Beno{\^i}t Macq, Christophe De~Vleeschouwer, and Marc Van~Droogenbroeck.
\newblock Multi-stream cellular test-time adaptation of real-time models evolving in dynamic environments.
\newblock pages 4472--4482, 2024.

\bibitem[Giancola and Ghanem(2021)]{giancola2021temporally}
Silvio Giancola and Bernard Ghanem.
\newblock Temporally-aware feature pooling for action spotting in soccer broadcasts.
\newblock In \emph{Proceedings of the IEEE/CVF conference on computer vision and pattern recognition}, pages 4490--4499, 2021.

\bibitem[Giancola et~al.(2018)Giancola, Amine, Dghaily, and Ghanem]{giancola2018soccernet}
Silvio Giancola, Mohieddine Amine, Tarek Dghaily, and Bernard Ghanem.
\newblock Soccernet: A scalable dataset for action spotting in soccer videos.
\newblock In \emph{Proceedings of the IEEE conference on computer vision and pattern recognition workshops}, pages 1711--1721, 2018.

\bibitem[Giancola et~al.(2022)Giancola, Cioppa, Deli{\`e}ge, Magera, Somers, Kang, Zhou, Barnich, De~Vleeschouwer, Alahi, et~al.]{giancola2022soccernet}
Silvio Giancola, Anthony Cioppa, Adrien Deli{\`e}ge, Floriane Magera, Vladimir Somers, Le Kang, Xin Zhou, Olivier Barnich, Christophe De~Vleeschouwer, Alexandre Alahi, et~al.
\newblock Soccernet 2022 challenges results.
\newblock In \emph{Proceedings of the 5th International ACM Workshop on Multimedia Content Analysis in Sports}, pages 75--86, 2022.

\bibitem[Giancola et~al.(2025)Giancola, Cioppa, Ghanem, and Van~Droogenbroeck]{Giancola_2025}
Silvio Giancola, Anthony Cioppa, Bernard Ghanem, and Marc Van~Droogenbroeck.
\newblock \emph{Deep Learning for Action Spotting in Association Football Videos}, page 427–459.
\newblock WORLD SCIENTIFIC, 2025.

\bibitem[Gong et~al.(2022)Gong, Jeong, Kim, Kim, Shin, and Lee]{gong2022note}
Taesik Gong, Jongheon Jeong, Taewon Kim, Yewon Kim, Jinwoo Shin, and Sung-Ju Lee.
\newblock Note: Robust continual test-time adaptation against temporal correlation.
\newblock \emph{Advances in Neural Information Processing Systems}, 35:\penalty0 27253--27266, 2022.

\bibitem[Gong et~al.(2023)Gong, Kim, Lee, Chottananurak, and Lee]{gong2023sotta}
Taesik Gong, Yewon Kim, Taeckyung Lee, Sorn Chottananurak, and Sung-Ju Lee.
\newblock Sotta: Robust test-time adaptation on noisy data streams.
\newblock In \emph{Thirty-seventh Conference on Neural Information Processing Systems (NeurIPS)}, 2023.

\bibitem[Grover and Etemad(2025)]{grover2025shiftaware}
Shivam Grover and Ali Etemad.
\newblock Shift-aware test time adaptation and benchmarking for time-series forecasting.
\newblock In \emph{Second Workshop on Test-Time Adaptation: Putting Updates to the Test! at ICML 2025}, 2025.

\bibitem[Hendrycks and Dietterich(2019)]{hendrycks2019benchmarking}
Dan Hendrycks and Thomas Dietterich.
\newblock Benchmarking neural network robustness to common corruptions and perturbations.
\newblock In \emph{International Conference on Learning Representations (ICLR)}, 2019.

\bibitem[Hoang et~al.(2024)Hoang, Vo, and Do]{hoang2024petta}
Trung-Hieu Hoang, Duc~Minh Vo, and Minh~N. Do.
\newblock Persistent test-time adaptation in recurring testing scenarios.
\newblock In \emph{Thirty-eighth Conference on Neural Information Processing Systems (NeurIPS)}, 2024.

\bibitem[Hong et~al.(2021)Hong, Fisher, Gharbi, and Fatahalian]{hong2021video}
James Hong, Matthew Fisher, Micha{\"e}l Gharbi, and Kayvon Fatahalian.
\newblock Video pose distillation for few-shot, fine-grained sports action recognition.
\newblock In \emph{Proceedings of the IEEE/CVF International Conference on Computer Vision}, pages 9254--9263, 2021.

\bibitem[Hong et~al.(2022)Hong, Zhang, Gharbi, Fisher, and Fatahalian]{hong2022spotting}
James Hong, Haotian Zhang, Micha{\"e}l Gharbi, Matthew Fisher, and Kayvon Fatahalian.
\newblock Spotting temporally precise, fine-grained events in video.
\newblock In \emph{Proceedings of the European Conference on Computer Vision (ECCV)}, 2022.

\bibitem[Houyon et~al.(2023)Houyon, Cioppa, Ghunaim, Alfarra, Halin, Henry, Ghanem, and Van~Droogenbroeck]{Houyon2023Online}
Joachim Houyon, Anthony Cioppa, Yasir Ghunaim, Motasem Alfarra, Ana{\"i}s Halin, Maxim Henry, Bernard Ghanem, and Marc Van~Droogenbroeck.
\newblock Online distillation with continual learning for cyclic domain shifts.
\newblock pages 2437--2446, 2023.

\bibitem[Islam~Fahim et~al.(2024)Islam~Fahim, Innat, and Boutellier]{ST2ST}
Masud An-Nur Islam~Fahim, Mohammed Innat, and Jani Boutellier.
\newblock St2st: Self-supervised test-time adaptation for video action recognition.
\newblock In \emph{2024 IEEE/CVF Conference on Computer Vision and Pattern Recognition Workshops (CVPRW)}, pages 1057--1066, 2024.

\bibitem[Li et~al.(2016)Li, Wang, Shi, Liu, and Hou]{li2016revisiting}
Yanghao Li, Naiyan Wang, Jianping Shi, Jiaying Liu, and Xiaodi Hou.
\newblock Revisiting batch normalization for practical domain adaptation.
\newblock \emph{arXiv preprint arXiv:1603.04779}, 2016.

\bibitem[Liberatori et~al.(2024)Liberatori, Conti, Rota, Wang, and Ricci]{liberatori2024test}
Benedetta Liberatori, Alessandro Conti, Paolo Rota, Yiming Wang, and Elisa Ricci.
\newblock Test-time zero-shot temporal action localization.
\newblock In \emph{Proceedings of the IEEE/CVF conference on computer vision and pattern recognition}, pages 18720--18729, 2024.

\bibitem[Lim et~al.(2023)Lim, Kim, Choo, and Choi]{lim2023ttn}
Hyesu Lim, Byeonggeun Kim, Jaegul Choo, and Sungha Choi.
\newblock {TTN}: A domain-shift aware batch normalization in test-time adaptation.
\newblock In \emph{International Conference on Learning Representations (ICLR)}, 2023.

\bibitem[Lin et~al.(2023)Lin, Mirza, Kozinski, Possegger, Kuehne, and Bischof]{lin2023video}
Wei Lin, Muhammad~Jehanzeb Mirza, Mateusz Kozinski, Horst Possegger, Hilde Kuehne, and Horst Bischof.
\newblock Video test-time adaptation for action recognition.
\newblock In \emph{Proceedings of the IEEE/CVF Conference on Computer Vision and Pattern Recognition}, pages 22952--22961, 2023.

\bibitem[Lévy et~al.(2026)Lévy, Banville, Rapin, King, Moreau, and d'Ascoli]{lévy2026dancedetectclassifyevents}
Jarod Lévy, Hubert Banville, Jérémy Rapin, Jean-Remi King, Thomas Moreau, and Stéphane d'Ascoli.
\newblock Dance: Detect and classify events in eeg, 2026.

\bibitem[Mirza et~al.(2022)Mirza, Micorek, Possegger, and Bischof]{mirza2022norm}
M~Jehanzeb Mirza, Jakub Micorek, Horst Possegger, and Horst Bischof.
\newblock The norm must go on: Dynamic unsupervised domain adaptation by normalization.
\newblock In \emph{2022 IEEE/CVF Conference on Computer Vision and Pattern Recognition (CVPR)}, pages 14745--14755. IEEE, 2022.

\bibitem[Niloy et~al.(2024)Niloy, Ahmed, Raychaudhuri, Oymak, and Roy-Chowdhury]{niloy2024effective}
Fahim~Faisal Niloy, Sk~Miraj Ahmed, Dripta~S. Raychaudhuri, Samet Oymak, and Amit~K. Roy-Chowdhury.
\newblock Effective restoration of source knowledge in continual test time adaptation.
\newblock In \emph{IEEE/CVF Winter Conference on Applications of Computer Vision (WACV)}, 2024.

\bibitem[Niu et~al.(2022)Niu, Wu, Zhang, Chen, Zheng, Zhao, and Tan]{niu2022efficient}
Shuaicheng Niu, Jiaxiang Wu, Yifan Zhang, Yaofo Chen, Shijian Zheng, Peilin Zhao, and Mingkui Tan.
\newblock Efficient test-time model adaptation without forgetting.
\newblock In \emph{International conference on machine learning}, pages 16888--16905. PMLR, 2022.

\bibitem[Niu et~al.(2023)Niu, Wu, Zhang, Wen, Chen, Zhao, and Tan]{niu2023towards}
Shuaicheng Niu, Jiaxiang Wu, Yifan Zhang, Zhiquan Wen, Yaofo Chen, Peilin Zhao, and Mingkui Tan.
\newblock Towards stable test-time adaptation in dynamic wild world.
\newblock \emph{arXiv preprint arXiv:2302.12400}, 2023.

\bibitem[Peek et~al.(2025)Peek, Ross, Williamson, Georgieva, Andersen, Meyer, Gouttebarge, Dahlen, Clarke, and Serner]{peek2025consensus}
Kerry Peek, Andrew~G. Ross, Paula~R. Williamson, Julia Georgieva, Thor~Einar Andersen, Tim Meyer, Vincent Gouttebarge, Sara Dahlen, Mike Clarke, and Andreas Serner.
\newblock Consensus on the descriptors, definitions, and reporting methods for heading in football studies: A delphi study.
\newblock \emph{PLOS ONE}, 20\penalty0 (7):\penalty0 e0327189, 2025.

\bibitem[Rao et~al.(2025)Rao, Wu, Jiang, Zhang, Wang, and Xie]{rao2025towards}
Jiayuan Rao, Haoning Wu, Hao Jiang, Ya Zhang, Yanfeng Wang, and Weidi Xie.
\newblock Towards universal soccer video understanding.
\newblock In \emph{Proceedings of the IEEE/CVF Conference on Computer Vision and Pattern Recognition (CVPR)}, 2025.

\bibitem[Santra et~al.(2025)Santra, Chudasama, Wasnik, and Balasubramanian]{santra2025precise}
Sanchayan Santra, Vishal Chudasama, Pankaj Wasnik, and Vineeth~N Balasubramanian.
\newblock Precise event spotting in sports videos: Solving long-range dependency and class imbalance.
\newblock In \emph{Proceedings of the Computer Vision and Pattern Recognition Conference}, pages 3163--3172, 2025.

\bibitem[Schneider et~al.(2020)Schneider, Rusak, Eck, Bringmann, Brendel, and Bethge]{schneider2020improving}
Steffen Schneider, Evgenia Rusak, Luisa Eck, Oliver Bringmann, Wieland Brendel, and Matthias Bethge.
\newblock Improving robustness against common corruptions by covariate shift adaptation.
\newblock In \emph{Advances in Neural Information Processing Systems (NeurIPS)}, pages 11539--11551, 2020.

\bibitem[Shao et~al.(2020)Shao, Zhao, Dai, and Lin]{shao2020finegym}
Dian Shao, Yue Zhao, Bo Dai, and Dahua Lin.
\newblock Finegym: A hierarchical video dataset for fine-grained action understanding.
\newblock In \emph{Proceedings of the IEEE/CVF Conference on Computer Vision and Pattern Recognition (CVPR)}, pages 2616--2625, 2020.

\bibitem[Soares et~al.(2022)Soares, Shah, and Biswas]{soares2022temporally}
Joao~VB Soares, Avijit Shah, and Topojoy Biswas.
\newblock Temporally precise action spotting in soccer videos using dense detection anchors.
\newblock In \emph{2022 IEEE International Conference on Image Processing (ICIP)}, pages 2796--2800. IEEE, 2022.

\bibitem[Su et~al.(2024)Su, Guo, Yao, Yang, Wang, and Huang]{su2024unraveling}
Zixian Su, Jingwei Guo, Kai Yao, Xi Yang, Qiufeng Wang, and Kaizhu Huang.
\newblock Unraveling batch normalization for realistic test-time adaptation.
\newblock In \emph{Proceedings of the AAAI conference on artificial intelligence}, pages 15136--15144, 2024.

\bibitem[Tomar et~al.(2024)Tomar, Vray, Thiran, and Bozorgtabar]{tomar2024unmixtns}
Devavrat Tomar, Guillaume Vray, Jean-Philippe Thiran, and Behzad Bozorgtabar.
\newblock Un-mixing test-time normalization statistics: Combatting label temporal correlation.
\newblock In \emph{International Conference on Learning Representations (ICLR)}, 2024.

\bibitem[Tseng et~al.(2026)Tseng, Zheng, Wu, Liao, Li, Shuai, and Cheng]{tseng2026poolenoughmulticlustermemory}
Yu-Wen Tseng, Xingyi Zheng, Ya-Chen Wu, I-Bin Liao, Yung-Hui Li, Hong-Han Shuai, and Wen-Huang Cheng.
\newblock One pool is not enough: Multi-cluster memory for practical test-time adaptation, 2026.

\bibitem[Wang et~al.(2020)Wang, Shelhamer, Liu, Olshausen, and Darrell]{wang2020tent}
Dequan Wang, Evan Shelhamer, Shaoteng Liu, Bruno Olshausen, and Trevor Darrell.
\newblock Tent: Fully test-time adaptation by entropy minimization.
\newblock \emph{arXiv preprint arXiv:2006.10726}, 2020.

\bibitem[Wang et~al.(2022)Wang, Fink, Van~Gool, and Dai]{wang2022continual}
Qin Wang, Olga Fink, Luc Van~Gool, and Dengxin Dai.
\newblock Continual test-time domain adaptation.
\newblock In \emph{Proceedings of the IEEE/CVF conference on computer vision and pattern recognition}, pages 7201--7211, 2022.

\bibitem[Wang et~al.(2023)Wang, Huang, Ik, and Peng]{wang2023shuttleset}
Wei-Yao Wang, Yung-Chang Huang, Tsi-Ui Ik, and Wen-Chih Peng.
\newblock Shuttleset: A human-annotated stroke-level singles dataset for badminton tactical analysis.
\newblock In \emph{Proceedings of the 29th ACM SIGKDD Conference on Knowledge Discovery and Data Mining (KDD)}, 2023.

\bibitem[Xarles et~al.(2023)Xarles, Escalera, Moeslund, and Clap{\'e}s]{xarles2023astra}
Artur Xarles, Sergio Escalera, Thomas~B Moeslund, and Albert Clap{\'e}s.
\newblock Astra: An action spotting transformer for soccer videos.
\newblock In \emph{Proceedings of the 6th International Workshop on Multimedia Content Analysis in Sports}, pages 93--102, 2023.

\bibitem[Xarles et~al.(2024)Xarles, Escalera, Moeslund, and Clap{\'e}s]{xarles2024t}
Artur Xarles, Sergio Escalera, Thomas~B Moeslund, and Albert Clap{\'e}s.
\newblock T-deed: Temporal-discriminability enhancer encoder-decoder for precise event spotting in sports videos.
\newblock In \emph{Proceedings of the IEEE/CVF Conference on Computer Vision and Pattern Recognition}, pages 3410--3419, 2024.

\bibitem[Xarles et~al.(2026)Xarles, Escalera, Moeslund, and Clap{\~A}{\v{S}}s]{xarles2026adaspot}
Artur Xarles, Sergio Escalera, Thomas~B Moeslund, and Albert Clap{\~A}{\v{S}}s.
\newblock Adaspot: Spend resolution where it matters for precise event spotting.
\newblock \emph{arXiv preprint arXiv:2602.22073}, 2026.

\bibitem[Xiong et~al.(2024)Xiong, Yang, Song, Wang, and Xu]{ModalityCollaborative}
Baochen Xiong, Xiaoshan Yang, Yaguang Song, Yaowei Wang, and Chang~sheng Xu.
\newblock Modality-collaborative test-time adaptation for action recognition.
\newblock In \emph{2024 IEEE/CVF Conference on Computer Vision and Pattern Recognition (CVPR)}, pages 26722--26731, 2024.

\bibitem[Xu et~al.(2022)Xu, Rao, Yu, Chen, Zhou, and Lu]{xu2022finediving}
Jinglin Xu, Yongming Rao, Xumin Yu, Guangyi Chen, Jie Zhou, and Jiwen Lu.
\newblock Finediving: A fine-grained dataset for procedure-aware action quality assessment.
\newblock In \emph{Proceedings of the IEEE/CVF conference on computer vision and pattern recognition}, pages 2949--2958, 2022.

\bibitem[Yu et~al.(2024)Yu, Sheng, He, and Liang]{yu2024stamp}
Yongcan Yu, Lijun Sheng, Ran He, and Jian Liang.
\newblock Stamp: Outlier-aware test-time adaptation with stable memory replay.
\newblock In \emph{European Conference on Computer Vision}, pages 375--392. Springer, 2024.

\bibitem[Yuan et~al.(2023)Yuan, Xie, and Li]{yuan2023robust}
Longhui Yuan, Binhui Xie, and Shuang Li.
\newblock Robust test-time adaptation in dynamic scenarios.
\newblock In \emph{Proceedings of the IEEE/CVF Conference on Computer Vision and Pattern Recognition}, pages 15922--15932, 2023.

\bibitem[Zhou et~al.(2021)Zhou, Kang, Cheng, He, and Xin]{zhou2021feature}
Xin Zhou, Le Kang, Zhiyu Cheng, Bo He, and Jingyu Xin.
\newblock Feature combination meets attention: Baidu soccer embeddings and transformer based temporal detection.
\newblock \emph{arXiv preprint arXiv:2106.14447}, 2021.

\bibitem[Zhou et~al.(2024)Zhou, Tian, Cheung, See, and Zhang]{zhou2024resitta}
Xingzhi Zhou, Zhiliang Tian, Ka~Chun Cheung, Simon See, and Nevin~L. Zhang.
\newblock Resilient practical test-time adaptation: Soft batch normalization alignment and entropy-driven memory bank.
\newblock \emph{arXiv preprint arXiv:2401.14619}, 2024.

\end{thebibliography}
